\documentclass[10pt,twocolumn,letterpaper]{article}

\usepackage[pagenumbers]{cvpr2023_stylekit/cvpr} %

\usepackage[T1]{fontenc}
\usepackage{graphicx}
\usepackage{amsmath}
\usepackage{amssymb}
\usepackage{booktabs}
\usepackage{duckuments}
\usepackage{siunitx}
\usepackage{listings} %

\newcommand{\cmark}{\textcolor{green!60!black}{$\checkmark$}}
\newcommand{\xmark}{\textcolor{red!70!black}{$\times$}}
\newcommand{\pmark}{\textcolor{orange!80!black}{$\triangle$}}

\newcommand{\ours}{\emph{NavHumans}}
\newcommand{\ourshard}{\emph{NavHumans (hard)}}
\definecolor{mygreen}{RGB}{0, 156, 16}
\definecolor{myorange}{RGB}{219, 55, 0}
\newcommand{\gain}[1]{{\scriptsize\color{mygreen!70}#1}}
\newcommand{\loss}[1]{{\scriptsize\color{myorange!70}#1}}

\usepackage[pagebackref,breaklinks,colorlinks]{hyperref}

\usepackage[capitalize]{cleveref}
\crefname{section}{Sec.}{Secs.}
\Crefname{section}{Section}{Sections}
\Crefname{table}{Table}{Tables}
\crefname{table}{Tab.}{Tabs.}

\def\paperID{7149} %
\def\confName{CVPR}
\def\confYear{2027}

\title{NavHumans: Safety-Critical Pedestrian Scenarios for\\ Post-Training and Closed-Loop Evaluation}

\author{Mariia Gladkova$^{1,2}$\footnotemark[1] \quad Jens Petersen$^{1}$ \quad Shashanka Venkataramanan$^{1}$ \quad Davide Abati$^{1}$\\ Daniel Cremers$^{2}$ \quad Amirhossein Habibian$^{1}$
\\[2ex]
\centering
 $^1$Qualcomm AI Research, Netherlands\footnotemark[2]  \hspace{3em} $^2$Technical University of Munich
}

\newcommand{\mc}[2]{\multicolumn{#1}{c}{#2}}

\newcommand{\red}[1]{{\color{red}{#1}}}

\newcommand{\citeme}[1]{\red{[XX]}}
\newcommand{\refme}[1]{\red{(XX)}}

\makeatletter
\newcommand{\vast}[1]{\bBigg@{#1}}
\makeatother

\makeatletter
\newcommand*\bdot{\mathpalette\bdot@{.7}}
\newcommand*\bdot@[2]{\mathbin{\vcenter{\hbox{\scalebox{#2}{$\m@th#1\bullet$}}}}}
\makeatother

\makeatletter
\DeclareRobustCommand\onedot{\futurelet\@let@token\@onedot}
\def\@onedot{\ifx\@let@token.\else.\null\fi\xspace}

\def\eg{\emph{e.g}\onedot} 
\def\ie{\emph{i.e}\onedot}

\makeatother

\begin{document}

\twocolumn[{%
\renewcommand\twocolumn[1][]{#1}%
\maketitle
\begin{center}
\vspace{-1.2em}
\includegraphics[width=0.95\textwidth]{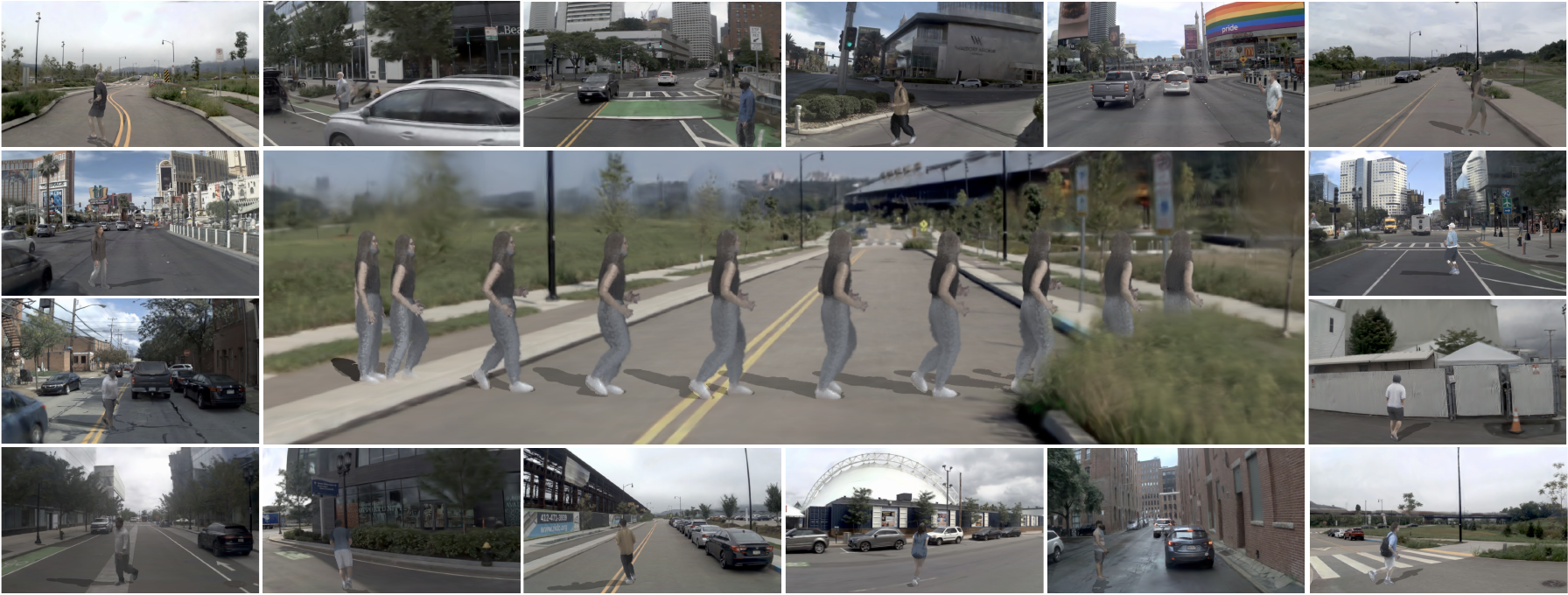}
\captionof{figure}{\textbf{\ours: a benchmark for pedestrian--ego interactions with realistic human assets in high-risk contexts.} Test cases span crossings in dense traffic, signalized and unsignalized intersections, and more generally entering the roadway in undesignated locations. More examples can be found in the supplementary material.}\label{fig:human-teaser}
\vspace{0.5em}
\end{center}
}]

{\renewcommand{\thefootnote}{\fnsymbol{footnote}}\setcounter{footnote}{0}%
\footnotetext[1]{\scriptsize The work was done during internship at Qualcomm AI Research, Netherlands.}%
\footnotetext[2]{\scriptsize Qualcomm AI Research is an initiative of Qualcomm Technologies, Inc.}%
}\setcounter{footnote}{0}\renewcommand{\thefootnote}{\arabic{footnote}}

\begin{abstract}
End-to-end driving planners are trained and evaluated on real-world logs recorded under safe, everyday driving, which rarely contain safety-critical scenarios such as a pedestrian stepping out from behind a parked vehicle or crossing outside a marked crosswalk. In NAVSIM v1, only 3.5\% of training sequences contain a pedestrian crossing event, and a much smaller percentage happen outside of designated locations such as crosswalks---too few to provide a reliable training signal for high-risk contexts. We introduce NavHumans, a benchmark and data generator for pedestrian-ego conflicts in photorealistic closed-loop simulation. The benchmark contains 277 scenes, scored with a closed-loop protocol on general driving (PDMS) and pedestrian collision avoidance. The data generator procedurally inserts pedestrians into 3D Gaussian Splatting reconstructions of real driving scenes in a way that ensures a collision along the recorded trajectory while leaving sufficient response time to prevent it. This approach produces safety-critical training scenarios at scale for both RL and supervised fine-tuning. Training on generated scenes reduces pedestrian-collision rates from 28.9\% to 7.2\% for VADv2 and from 47.3\% to 20.1\% for DriveVLA-W0, while improving driving scores and maintaining performance on the original scenes without inserted pedestrians.
\end{abstract}

\setlength{\parindent}{0pt} %

\section{Introduction}
A crucial requirement for end-to-end autonomous systems is safety towards Vulnerable Road Users (VRUs) such as pedestrians.
However, these models are typically trained on large-scale real-world driving logs~\cite{dauner2024navsim,karnchanachari2024nuplan,sun2020waymo}, capturing common and safe scenarios, such as pedestrians crossing at traffic lights and at designated zebra crossings. 
It remains therefore unclear how driving planners would react to rare events that are absent from the recorded training data, such as pedestrians suddenly stepping out from the sidewalk, crossing outside marked crosswalks, or intersecting the ego trajectory at an unsignalized intersection.
For example, in the NAVSIM v1~\cite{dauner2024navsim} dataset, only 3.5\% of training sequences contain any kind of human crossing event, and only a handful of them capture human crossing within 2 meters of the ego, i.e., in a high-risk context. 
As a result, safety-critical encounters cannot easily be mined from existing driving logs, and a reliable evaluation benchmark cannot be built from these scarce recordings.

Existing closed-loop simulators cannot fully solve this limitation either.
While graphics-based frameworks such as CARLA~\cite{dosovitskiy2017carla} and MetaDrive~\cite{li2022metadrive} can integrate pedestrians as controlled actors, the large sim-to-real domain gap limits their use for real-world driving planners~\cite{zuo2025ralad, jia2024bench2drive}.
To overcome this issue, recent simulators rely on neural reconstructions as real scene representations, and supply renders from 3D Gaussian Splatting (3DGS)~\cite{kerbl20233dgs} for training and evaluation of camera-based planners~\cite{zhou2025hugsim, cao2025pseudosimulation, gao2026rad, li2026worldengine}. 
However, these methods either omit pedestrians altogether~\cite{ljungbergh2024neuroncap, li2025mtgs} or replay their recorded motion~\cite{zhou2025hugsim,gao2026rad}, limiting controllability and lacking high-risk interactions.
Controllable driving world models~\cite{ren2025cosmos,wong2026pointasskeleton} allow arbitrary insertion of new VRUs, but do not guarantee fidelity with respect to the 3D control.

In this work, we propose \ours, a benchmark and data generator for unsafe pedestrian interactions in photorealistic closed-loop simulation. 
Building on NAVSIMv1~\cite{dauner2024navsim}, we first construct a database of animated human assets by leveraging state-of-the-art human reconstruction models and motion modeling~\cite{qiu2025lhmpp, genmo2025}.
We then insert these assets into 3DGS~\cite{li2025mtgs} reconstructions.
More specifically, by using a set of geometric, semantic, and kinematic checks, we ensure that collision hazards on the road are physically plausible while allowing the ego vehicle enough time to react.
We then composite the animated human into the scene using appearance and motion harmonization. Examples are shown in~\cref{fig:human-teaser}. 
Finally, we post-train a suite of camera-based planners on automatically generated scenarios and evaluate their performance. Across diverse training recipes, including both supervised and reinforcement-learning finetuning, they achieve up to 75\% fewer human collisions and up to 29 points higher overall driving score (PDMS).

In summary, our contributions are as follows:
\begin{itemize}
    \item We introduce \ours, a benchmark for closed-loop evaluation of driving planners in safety-critical pedestrian interactions, consisting of 277 scenarios with a verified feasible response for every scene. 
    \item We propose an automated scalable data generation pipeline that augments existing driving scenes with animated, harmonized humans in safety-critical contexts.
    \item We demonstrate that supervised and reinforcement-learning post-training on generated scenarios significantly improves human-safe behavior, using three different planners with diverse training recipes: VADv2~\cite{bo2026vadv2}, DriveVLA-W0~\cite{li2026drivevla}, and AutoVLA~\cite{zhou2025autovla}.
\end{itemize}

\begin{table}[t]
\centering
\setlength{\tabcolsep}{2.5pt}
\renewcommand{\arraystretch}{0.95}
\resizebox{\columnwidth}{!}{%
\begin{tabular}{@{}lcccccc@{}}
\toprule
 & \multicolumn{2}{c}{Scenes} & \multicolumn{2}{c}{Training} & \multicolumn{2}{c}{Evaluation} \\
\cmidrule(lr){2-3} \cmidrule(lr){4-5} \cmidrule(l){6-7}
 & Real & Human safety- & Trajectory & Scalable & Controllable & Closed- \\
 & context & critical & supervision & generation & scenarios & loop \\
\midrule
nuScenes~\cite{caesar2020nuscenes}            & \cmark & \xmark & \cmark & \xmark & \xmark & \xmark \\
NAVSIM~\cite{dauner2024navsim}                & \cmark & \xmark & \cmark & \xmark & \xmark & \pmark$^\dagger$ \\
WOD-E2E~\cite{xu2026wod}                      & \cmark & \pmark & \cmark & \xmark & \xmark & \xmark \\
PhysicalAI-Synth~\cite{nvidia2026physaisynth} & \xmark & \cmark & \xmark & \cmark & \pmark$^\S$ & \xmark \\
Bench2Drive~\cite{jia2024bench2drive}         & \xmark & \cmark & \cmark & \cmark & \cmark & \cmark \\
ControlPed$^\ast$~\cite{liu2026controlped}    & \cmark & \cmark & \xmark & \cmark & \cmark & \xmark \\
NavSafe-$\infty^\ast$~\cite{bao2026navsafe}   & \cmark & \cmark & \xmark & \pmark$^\ddagger$ & \cmark & \cmark \\
\midrule
\ours~(Ours)                                  & \cmark & \cmark & \cmark & \cmark & \cmark & \cmark \\
\bottomrule
\end{tabular}%
}
\caption{\textbf{Comparison of driving datasets and benchmarks.}
\pmark{} denotes partial support: In WOD-E2E, pedestrian scenarios account for 0.03\% of recorded driving episodes; $^\dagger$Non-reactive pseudo-simulation; $^\ddagger$Scenarios are instantiated per event type rather than generated automatically; $^\S$Generated with an internal simulator. $^\ast$Concurrent work. Only \ours{} combines scalable generation of training data with closed-loop evaluation of pedestrian-ego conflicts in real scenes.}
\vspace{-1em}
\label{tab:dataset-comparison}
\end{table}
\section{Related work}
\label{sec:related}
\paragraph{Pedestrians in driving benchmarks.}
Pedestrian behavior has largely been studied as a perception and prediction problem, \eg, crossing-intention and trajectory prediction on JAAD~\cite{rasouli2017jaad} and PIE~\cite{rasouli2019pie}, recently also with VLMs~\cite{mishra2026pedestrianqa}. End-to-end driving benchmarks, in contrast, treat pedestrian interactions as one of many long-tail cases~\cite{xu2026wod,jia2024bench2drive,bao2026navsafe}. We summarize existing works in \cref{tab:dataset-comparison}.

nuScenes~\cite{caesar2020nuscenes} and NAVSIM~\cite{dauner2024navsim} provide real-world context for camera-based planners, but their logs mostly contain everyday driving and lack safety-critical episodes~\cite{li2026worldengine}. WOD-E2E~\cite{xu2026wod} mines long-tail scenarios, including pedestrian interactions, which account for only 0.03\% of the recorded driving. interPlan~\cite{hallgarten2024interplan} augments real nuPlan~\cite{nuplan} scenarios with rare events, including jaywalkers, but offers data unsuitable for camera-based planners. PhysicalAI-Synth~\cite{nvidia2026physaisynth} and Bench2Drive~\cite{jia2024bench2drive} provide safety-critical scenarios at scale, but are built on graphics-based simulators and thus suffer from the sim-to-real gap of synthetic environments~\cite{jia2024bench2drive}. In contrast, \ours{} offers a scalable and controllable framework for generating safety-critical pedestrian scenarios in reconstructions of real scenes.

In concurrent work, ControlPed~\cite{liu2026controlped} inserts human assets into reconstructed nuScenes~\cite{caesar2020nuscenes} scenes along synthesized conflict trajectories and evaluates end-to-end planners in open-loop. NavSafe-$\infty$~\cite{bao2026navsafe} evaluates 20 end-to-end policies in closed-loop on 280 scenarios across 28 event types, including a category of crashes involving VRUs. We focus solely on pedestrian conflicts and show that post-training on our generated scenarios improves closed-loop safety for three planners.

\paragraph{Pedestrians in driving simulations.}
Neural simulators bridge sim-to-real gap of graphics simulators~\cite{dosovitskiy2017carla, jia2024bench2drive} by running closed-loop evaluation and training in 3DGS reconstructions
of real logs~\cite{cao2025pseudosimulation,zhou2025hugsim,gao2026rad,li2026worldengine}.
In these reconstructions, pedestrians are mostly excluded~\cite{li2025mtgs} or modeled as rigid, non-articulated objects~\cite{zhou2025hugsim}.
OmniRe~\cite{chen2025omnire} models pedestrians as SMPL-driven~\cite{loper2015smpl} Gaussians and SIMSplat~\cite{park2026simsplat} inserts pedestrian assets through language-driven editing, but neither builds interaction scenarios with a planner in the loop. Generative world
models~\cite{ren2025cosmos,wong2026pointasskeleton} place agents through boxes or depth templates, but the final image comes from a learned generator whose adherence to these conditions is not guaranteed~\cite{ren2025cosmos}. Instead, we insert articulated Gaussian humans, built using pre-trained human reconstruction~\cite{qiu2025lhmpp} and motion generation~\cite{genmo2025} models, into 3DGS reconstructions~\cite{li2026worldengine}, ensuring coherence between the desired scene state and the resulting rendered image.

\section{Pedestrian Scenario Generation}
\label{sec:method}

This section describes our procedural generation of safety-critical pedestrian scenarios, which can be summarized in three logical steps: First, we curate a library of animated human assets for insertion into 3DGS-reconstructed scenes. 
Then, we craft plausible trajectories for the pedestrians in these background scenes, ensuring they intersect the original ego vehicle trajectory while allowing enough reaction time to brake or avoid the pedestrians.
Finally, we visually harmonize the inserted assets using contrast matching and shadow projection to ensure their appearance is natural and fits the content of the original scene.
We illustrate the general procedures of each step in the remainder of this section, and refer the interested reader to the supplementary material for more detailed information. An overview of this pipeline is shown in \cref{fig:pedestrian-insertion}.

\begin{figure}[t]
\centering
\includegraphics[width=\linewidth]{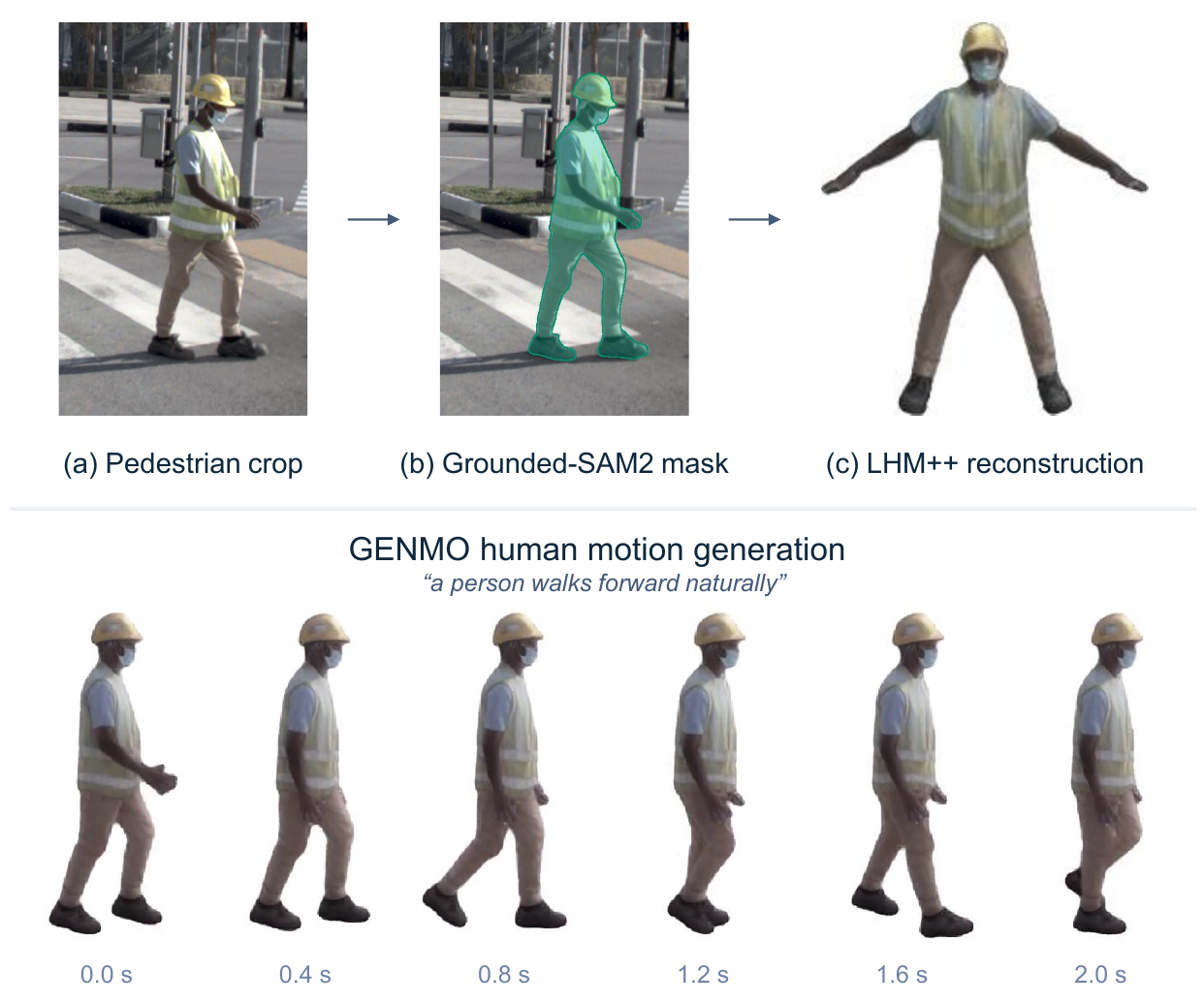}
\caption{\textbf{Animated library generation.} 
We first extract 3DGS reconstructions of pedestrians via LHM++~\cite{qiu2025lhmpp}. We then animate them with GENMO~\cite{genmo2025} by conditioning on text prompts.
}
\vspace{-1em}
\label{fig:asset-library}
\end{figure}

\begin{figure*}[t]
    \centering
    \includegraphics[width=0.9\textwidth]{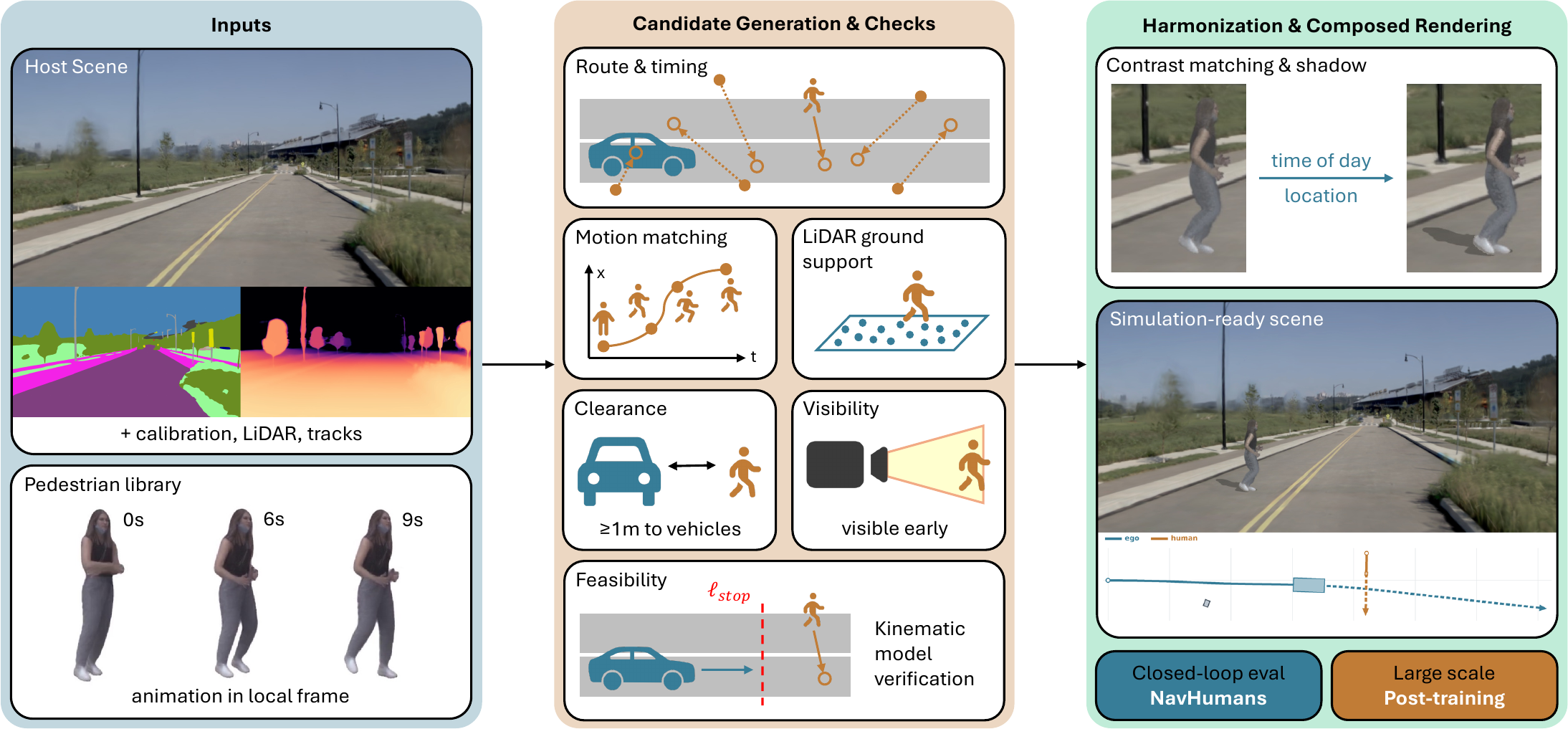}
    \caption{\textbf{Pedestrian insertion pipeline.} A human reconstruction model~\cite{qiu2025lhmpp} supplies human 3DGS and SMPL~\cite{loper2015smpl} skeleton, while a human animation model~\cite{genmo2025} generates text-driven SMPL parameters, which we transfer to the human shape. Our method generates trajectory proposals and verifies ground support, traffic clearance, camera projection, and a match between local animation and proposed translation. A simple kinematic model ensures that there is sufficient time to stop. Finally, we combine accepted tracks and animated Gaussians with the scene, with harmonized human appearance and projected shadows. These scenes are later used to train and test end-to-end driving planners.}
    \vspace{-1em}
    \label{fig:pedestrian-insertion}
\end{figure*}

\paragraph{Animated human library generation.}
Our reusable human asset library is constructed from a base dataset, NAVSIM's \cite{dauner2024navsim} \emph{navtrain} in our case (we use the same subset as the authors of WorldEngine \cite{li2026worldengine}).
We target annotated pedestrian tracks in the recorded driving scenes. 
Crucially, these are usually recorded in safe contexts, such as walking on the sidewalk.
For each of them, crops are selected from front-camera images and filtered by bounding-box size and occlusion level.
We then segment the accepted crops using Grounded-SAM2~\cite{ravi2024sam2segmentimages}.
For each pedestrian, we obtain up to 7 segments, which we use to reconstruct its 3D shape and appearance using the LHM++ human reconstruction pipeline~\cite{qiu2025lhmpp}.
This procedure results in a set of static reconstructed humans in a canonical pose, parametrized by the SMPL model \cite{loper2015smpl}.
To use them for simulation, we generate plausible articulations with an off-the-shelf human animation model, GENMO~\cite{genmo2025}, which produces articulations from source images and a predefined set of 11 text prompts. These animations are defined in the model's own frame and must later be transferred into the global world space.
With this simple pipeline, we generate a total of 550 animated humans, suitable for compositing into 3DGS scenes to create safety-critical scenarios.
An example of human reconstruction and articulation is illustrated in \cref{fig:asset-library}.
\paragraph{Scenario generation.}
We insert animated humans into 3DGS reconstructions~\cite{li2025mtgs} of the \emph{navtrain} (\emph{navtest} for our \ours\ benchmark) scenes, where we make use of the existing reconstructions released as part of the WorldEngine simulator~\cite{li2026worldengine}.
Every scene comes with source images, scene geometry, camera calibrations, vehicle/ego trajectories, LiDAR sweeps, and a bird's-eye-view map that we use as supporting information to guide our insertion.
Our insertion protocol focuses on two simple guidelines.
First, the pedestrian trajectory should pose a \emph{challenging} encounter for the ego-vehicle, meaning it would require a response such as braking or evasion.
In addition, the encounter should be such that the collision is \emph{avoidable}, i.e. there is sufficient time for the response, as scenarios in which hitting the pedestrian is inevitable would offer limited guidance to learn safe driving behavior.
Our procedural method first samples a candidate background 3DGS scene and animated actor, and proposes a trajectory by sampling a starting position on the side of the road, a crossing direction intersecting the ego trajectory, a walking speed and a start time.
This sampling results in a crossing route that then undergoes several checks.
First, we verify that the sampled walking speed matches the asset's local joint articulations, with some tolerance for gait playback speed: a candidate whose crossing speed does not match the local articulations is rejected (\emph{motion matching}). 
Moreover, we ensure the trajectory's physical plausibility by attaching the pedestrian's position to the ground plane (\emph{ground support}), extracted based on LiDAR geometry, and by verifying it does not pass through other parked or moving cars (\emph{clearance check}).
Then, we check whether the pedestrian's trajectory crosses the ego's path within the simulation time, and collect the first timestep $t_{\rm vis}$ at which it is sufficiently visible in the camera's field of view to run the final feasibility checks.
\begin{figure*}[t]
    \centering
    \includegraphics[width=\textwidth]{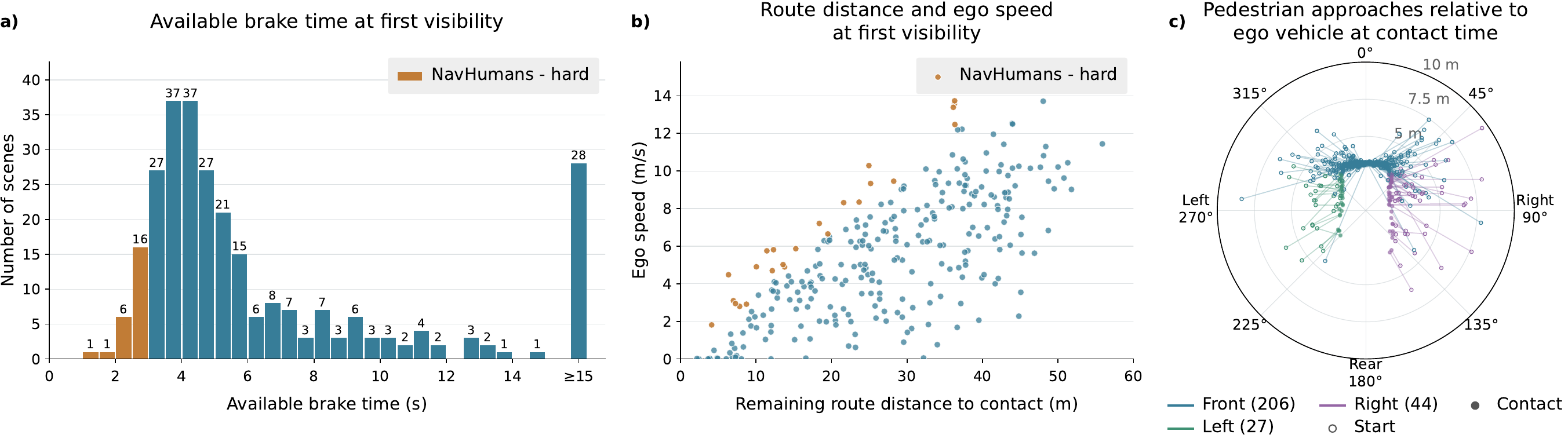}
    \caption{\textbf{\ours~benchmark statistics.} a) The mode of required brake times is at ca. $4$\,s, while scenarios requiring $<3$\,s make up the \ourshard{} subset; b) Scatter plot of distance and ego velocity that are used to calculate the available brake time; c) Pedestrian trajectories plotted relative to where the collision would occur if the ego followed the original trajectory.}
    \vspace{-1em}
    \label{fig:benchmark-statistics}
\end{figure*}
\paragraph{Feasibility check.}
To verify whether a simple braking response can prevent a collision, we use a longitudinal kinematic model: the ego follows its recorded path, but can slow down, wait for the pedestrian to pass, and accelerate again to resume ego progress.
Let $\ell_t$ denote the distance traveled along this path and $v_t$ the ego speed at time $t$.
We simulate their evolution as $v_{t+1}=\max(0,v_t-b_t\Delta t)$ and $\ell_{t+1}=\ell_t+v_{t+1}\Delta t$,
where $b_t$ is the brake deceleration and $\Delta t$ the time delta ($0.5$\,s for our data).
We define $t_b$ as the time at which braking can start, which can be any time after $t_{\rm vis}$ plus an additional reaction margin of $0.4$\,s.

For each brake point, the constant deceleration needed to stop safely before the crossing pedestrian is
\begin{align}
\label{eq:kinematic_2}
  b(t_b)=
  \frac{v_{\rm log}(t_b)^2}
  {2[\ell_{\rm stop}-\ell_{\rm log}(t_b)]}\;,
  \\
  \ell_{\rm stop}=\ell_p-(L/2+r_p+m)\;.
\end{align}
In \cref{eq:kinematic_2}, $v_{\rm log}$ and $l_{\rm log}$ are recorded velocity and position, and $\ell_{\rm stop}$ denotes the latest ego-location at which the ego can progress on its trajectory without impacting the pedestrian's safety.
Specifically, it is computed from the expected collision location $\ell_p$, the ego vehicle length $L$, the radius of a circle enclosing the pedestrian $r_p$ and an additional clearance margin $m=0.8$\,m.
We compute the required deceleration at all possible brake points $t_b$ before collision.
If there is a brake point with $b(t_b)\leq 10$\,m/s$^2$, we mark the scenario as feasible.
We also reuse this kinematic model to generate pseudo-ground truth for supervised finetuning (see \cref{sec:experiments}).
More specifically, we consider the latest reaction response $t_b$ passing the aforementioned checks, wait for the pedestrian to pass, and resume ego-progress with a positive acceleration of $2$\,m/s$^2$.
\paragraph{Rendering.}
The aforementioned procedure delivers a scenario definition comprising a 3DGS scene, an animated human asset, and its trajectory. 
However, it doesn't guarantee the inserted pedestrian is visually realistic.
We take extra measures at rendering time to make sure the inserted human fits naturally into the scene.
First, we apply contrast correction to rasterized human pixels by matching their luminance histogram to the one derived from the surrounding background pixels.
Matching the pedestrian's lightness to its surroundings compensates for differences between capture and scene lighting, \eg, a pedestrian captured in the shade and inserted into a sunlit street. Additionally, we approximate a Gaussian shadow for the pedestrian by estimating the sunlight direction using the scene's capture timestamp and geographic location.
Every frame, the human's Gaussians are projected onto the ground plane along the light rays, and ground pixels falling under it are darkened by reducing their RGB values by approximately 30\%. 
\section{NavHumans benchmark}
\label{sec:benchmark}
We use the above-mentioned scenario generation pipeline to build \ours, a challenging evaluation benchmark comprising scenes where humans suddenly cross the road as the ego vehicle is approaching, in most cases in undesignated areas.
To this end, we adopt the rare-event subset of navtest~\cite{dauner2024navsim} from WorldEngine~\cite{li2026worldengine}, originally comprising 288 scenes.
Our insertion pipeline finds a valid insertion for 277 of them: the remaining 11 fail the placement checks within the sequence timespan.
This is because those scenes contain a stationary ego vehicle, for instance, waiting behind other stationary vehicles, or in the presence of dense traffic.
These situations leave no collision-free trajectory for the inserted pedestrian, as the planner's path is largely determined by surrounding traffic. Thus, we exclude them from the benchmark.

\cref{fig:benchmark-statistics} highlights relevant statistics of our benchmark.
Specifically, Fig. \hyperref[fig:benchmark-statistics]{4a} reports a distribution of the available brake time (i.e. time for reaction and deceleration), computed from the distance and ego vehicle speed when the human first becomes visible.
Most \ours\ scenarios fall within 3 and 6 seconds of available braking time, with a long tail of easier cases. 
Some sequences also require a quick planner response.
Specifically, we consider the sequences requiring braking within 3s from the pedestrian appearing as a challenging subset of 24 cases that we name \ourshard. 
Our evaluations in \cref{sec:experiments} report planner performances both on the full set and on the hard split.

Fig. \hyperref[fig:benchmark-statistics]{4b} resolves the available brake time based on ego speed and remaining route distance at first visibility.
As the figure shows, the benchmark contains a large variety along the two axes, going from stationary to faster urban driving, and from close to far pedestrians.
Importantly, it shows that \ourshard\ scenarios comprises a good mixture of situations in which either a close human or a faster ego speed reduce the available reaction time.

Finally, we plot in Fig. \hyperref[fig:benchmark-statistics]{4c} the pedestrian trajectories and collision points, relative to the position of the ego vehicle at collision time if it followed the original recorded trajectory.
Most of them occur at the front of the vehicle, with several cases involving contact on the left or right side. In general, the generated trajectories show a diverse distribution of starting locations and directions and thus cover a wide variety of encounters.

\paragraph{Event-centered closed-loop evaluation.}

We use the WorldEngine~\cite{li2026worldengine} simulator for closed-loop simulation of our scenarios.
WorldEngine scores a rollout over a fixed time window ($4$\,s by default) that starts at a fixed anchor point, typically in the beginning of the sequence.
A generated pedestrian-ego conflict may fall partly or entirely outside this window, so the score mainly reflects general driving ability rather than the planner's response to the pedestrian. We therefore center the evaluation window on the interaction. We define the event time $t_e$ as the first frame at which the inserted pedestrian has moved at least $0.25$\,m from its initial position, and score the window $[t_e - 1.5\,\text{s},\; t_e + 4.5\,\text{s}]$, clipped to the sequence length. Our central evaluation metric is simply human collision rate (\emph{H-Collisions}), but we also report PDMS~\cite{dauner2024navsim} (evaluated on the event window) and its constituent metrics. For PDMS calculation, collisions with pedestrians are treated like vehicle collisions, with the exception that they are automatically rated \emph{at-fault}, even if the collision is not in the front of the ego vehicle. Unless otherwise stated, we always evaluate in a reactive setting, where other actors follow a behavioral model (IDM~\cite{treiber2000idm}) instead of their recorded trajectory. The full protocol and a comparison with the standard anchor variant are provided in the supplementary material.

\begin{figure}
    \centering
    \includegraphics[width=\linewidth]{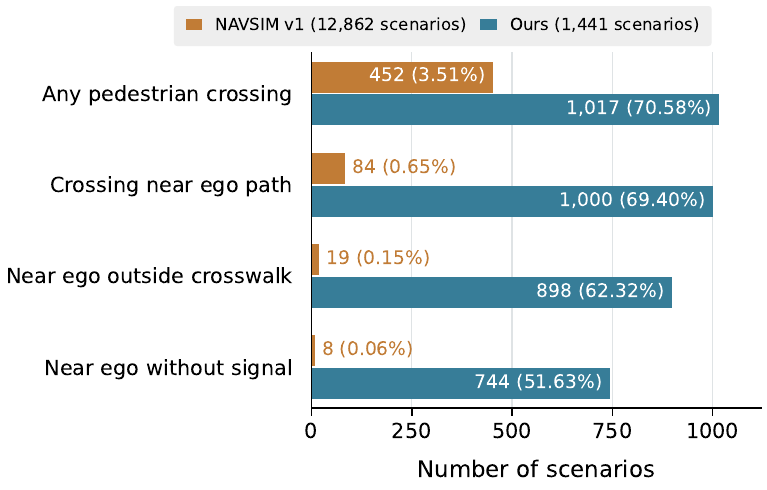}
    \caption{\textbf{Training data distribution.} Compared to the NAVSIM subset that we base our pipeline on, we can vastly increase the number of safety-critical pedestrian encounters. Data taken from our VADv2 / DriveVLA-W0 training, which uses 1k generated scenarios combined with 441 existing ones.}
    \vspace{-1em}
    \label{fig:training_data_statistics}
\end{figure}
\section{Experiments}
\label{sec:experiments}

\begin{table*}[t]
    \centering
    \scriptsize
    \sisetup{table-format=2.2, table-number-alignment=center, detect-weight=true, mode=text}
    \resizebox{0.95\textwidth}{!}{%
\begin{tabular}{l *{8}{S}}
  \toprule
  & \mc{4}{\ours}{} & \mc{4}{\ourshard}{} \\
  \cmidrule(lr){2-5}\cmidrule(lr){6-9}
  Model & {H-Collisions (\%) $\downarrow$} & {PDMS $\uparrow$} & {TTC $\uparrow$} & {Progress $\uparrow$} & {H-Collisions (\%) $\downarrow$} & {PDMS $\uparrow$} & {TTC $\uparrow$} & {Progress $\uparrow$} \\
  \midrule
  VADv2~\cite{bo2026vadv2} & 28.88 & 33.99 & 61.01 & 15.15 & 50.00 & 29.89 & 41.67 & 15.89 \\
  \quad+ our data & 7.22 & 53.92 & 90.97 & 12.45 & 20.83 & 48.33 & 75.00 & 15.17 \\
  \qquad$\Delta$ & {\gain{$-$75.0\%}} & {\gain{+58.6\%}} & {\gain{+49.1\%}} & {\loss{$-$17.8\%}} & {\gain{$-$58.3\%}} & {\gain{+61.7\%}} & {\gain{+80.0\%}} & {\loss{$-$4.5\%}} \\
\midrule
  DriveVLA-W0~\cite{li2026drivevla} & 47.29 & 12.29 & 36.75 & 10.38 & 62.50 & 7.70 & 20.83 & 6.15 \\
  \quad+ our data & 20.14 & 41.56 & 71.55 & 19.01 & 42.50 & 37.89 & 51.67 & 18.28 \\
  \qquad$\Delta$ & {\gain{$-$57.4\%}} & {\gain{+238.2\%}} & {\gain{+94.7\%}} & {\gain{+83.1\%}} & {\gain{$-$32.0\%}} & {\gain{+392.1\%}} & {\gain{+148.1\%}} & {\gain{+197.2\%}} \\
\midrule
  AutoVLA~\cite{zhou2025autovla} & 58.19 & 10.84 & 30.25 & 8.93 & 79.17 & 8.59 & 15.83 & 9.27 \\
  \quad+ our data & 43.83 & 18.38 & 43.10 & 11.20 & 41.67 & 29.63 & 50.00 & 14.62 \\
  \qquad$\Delta$ & {\gain{$-$24.7\%}} & {\gain{+69.6\%}} & {\gain{+42.5\%}} & {\gain{+25.4\%}} & {\gain{$-$47.4\%}} & {\gain{+244.9\%}} & {\gain{+215.8\%}} & {\gain{+57.7\%}} \\
  \bottomrule
\end{tabular}

    }
    \caption{\textbf{Closed-loop results on the \ours~benchmark.} Left: our full benchmark (277 scenes); right: \ourshard\ subset (24 hard scenes with braking time less than 3\,s). Reactive mode, event-centered evaluation; values are averaged over 5 evaluation runs. VADv2 and DriveVLA-W0 are post-trained on 1k generated scenarios, whereas AutoVLA is trained on 4{,}398, since its GRPO group filter discards most groups. Post-training reduces human collisions and improves PDMS and TTC for all planners on both splits.}
    \vspace{-1em}
    \label{tab:closed-loop-main}
\end{table*}

We seek to demonstrate that post-training on our generated scenarios improves driving performance on safety-critical pedestrian interactions, which we evaluate with our \ours\ benchmark.
To this end, we select planners that a) were already trained on NAVSIM data, b) have an officially released checkpoint, and c) come with an established post-training recipe. These criteria are fulfilled by VADv2~\cite{bo2026vadv2}, DriveVLA-W0~\cite{li2026drivevla}, and AutoVLA~\cite{zhou2025autovla}. These planners further share an operating frequency of 2\,Hz, which makes comparison easy.

\subsection{Post-Training}
VADv2~\cite{bo2026vadv2} and DriveVLA-W0~\cite{li2026drivevla} are finetuned on 1k generated scenarios with inserted pedestrians, and AutoVLA~\cite{zhou2025autovla} on 4{,}398 generated scenarios, as it uses GRPO for training, which rejects a large fraction of groups. We also add 441 existing scenes to VADv2 and DriveVLA-W0, and 1{,}388 scenes to the AutoVLA training corpora, to limit planners' forgetting in the absence of humans. All visual encoders remain frozen. In supervised fine-tuning, we use the pseudo-ground truth trajectories from our kinematic model for generated scenarios and logged trajectories for original ones.

\cref{fig:training_data_statistics} shows the frequency of rare pedestrian encounters between NAVSIM v1~\cite{dauner2024navsim} (\textit{navtrain} subset from~\cite{li2026worldengine}) and our generated training splits for VADv2 and DriveVLA-W0. Although NAVSIM v1 contains 452 pedestrian crossing events, most follow traffic regulations, such as using crosswalks and traffic signals. Our data is intended to provide training signals for rare, safety-critical pedestrian-ego scenarios, such as crossing in close proximity to the ego and outside designated crossing areas.

\paragraph{VADv2.}
For VADv2~\cite{bo2026vadv2}, we adopt the officially released checkpoint and post-training recipe from WorldEngine~\cite{li2026worldengine}. We start by rolling out the base policy in the closed-loop setting (described in the following section). At every planning step, we compute PDM sub-scores for all 8,192 vocabulary trajectories, and finetune the planner’s prediction heads with binary cross-entropy. The imitation loss is set to zero for the generated scenarios.

\paragraph{DriveVLA-W0.}
We start from the released Emu3-based DriveVLA-W0 checkpoint with the flow-matching action expert~\cite{li2026drivevla}, freeze the VLM backbone, and finetune the expert on the pseudo-groundtruth trajectories from our kinematic model. In an additional reward-weighted stage, we sample eight candidates per state from the current expert and weigh each candidate’s flow-matching loss by a within-group reward. The reward penalizes candidates that violate safety and route feasibility and adds a soft TTC-compliance term.

\paragraph{AutoVLA.}
We train the official authors' checkpoint of AutoVLA on our data in two stages. During SFT, we finetune the full language model, including the action-token embedding and output rows, again using the pseudo-ground truth from our kinematic model as supervision. No reasoning tokens are trained. During reinforcement learning finetuning (RLFT), we further train the language model with rank-16 LoRA adapters using the GRPO framework and a human-safety reward function. The reward is computed by rolling out each of the sixteen candidates in the closed-loop setting and assigning a penalty if the ego vehicle collides with the inserted pedestrian. Only groups that have a collision-free candidate with non-zero progress are kept for training.

\paragraph{Closed-loop rollouts.}
We run closed-loop rollout generation and evaluation in the WorldEngine~\cite{li2026worldengine} simulator. At each planning step (0.5\,s for 2\,Hz planners), cameras are rendered from the simulated ego pose in the MTGS~\cite{li2025mtgs} reconstruction, including the inserted pedestrian. The planner outputs a trajectory, which an LQR tracker with a kinematic bicycle model executes until the next planning step. For rollout generation, we split the generated scenes evenly between non-reactive (NR) simulation, in which other agents replay their logged trajectories, and reactive (R) simulation, in which they are controlled by IDM~\cite{treiber2000idm}. Pedestrians are non-reactive and follow trajectories prescribed by our data-generation method. The planners we evaluate in the following section all operate at a frequency of 2\,Hz. We further demonstrate the capability of our simulation setup to be extended to other planning frequencies, such as the native 10\,Hz data regime of Alpamayo~1.5~\cite{nvidia2025alpamayo}, in the supplementary material.

\subsection{Results}

\cref{tab:closed-loop-main} compares each planner on our \ours\ benchmark, before and after
post-training. All baselines have a much higher human collision rate (H-Collisions) on the hard split than on the full benchmark, confirming that available braking time captures scenario difficulty. Post-training reduces human collisions for all three planners and consistently improves PDMS and time-to-collision (TTC) in both evaluation setups. TTC applies to all actors here, not just pedestrians. On the full benchmark, VADv2 and DriveVLA-W0 reduce collisions by 21.7 \%-points and 27.2 \%-points, respectively. VADv2's progress decreases slightly (15.2$\rightarrow$12.5), as yielding delays it relative to the logged trajectory, whereas DriveVLA-W0 and AutoVLA gain progress because fewer collisions cut episodes short. Interestingly, AutoVLA has higher PDMS on the hard set than the full set after finetuning. This is because it produces more collisions with vehicles on the full set than on \ourshard\ (we only consider pedestrians for the definition of that set). AutoVLA's human collisions improve less overall (58.2\%$\rightarrow$43.8\%), but on the hard split, its collision rate drops to levels comparable to those of DriveVLA-W0, but from a much poorer baseline. We suspect that the former moderate improvement stems from the gap between perception and action, which is only partially resolved by our post-training. We provide additional results on AutoVLA's visual backbone in the supplementary material.

\begin{figure*}[t]
    \centering
    \includegraphics[width=0.93\textwidth]{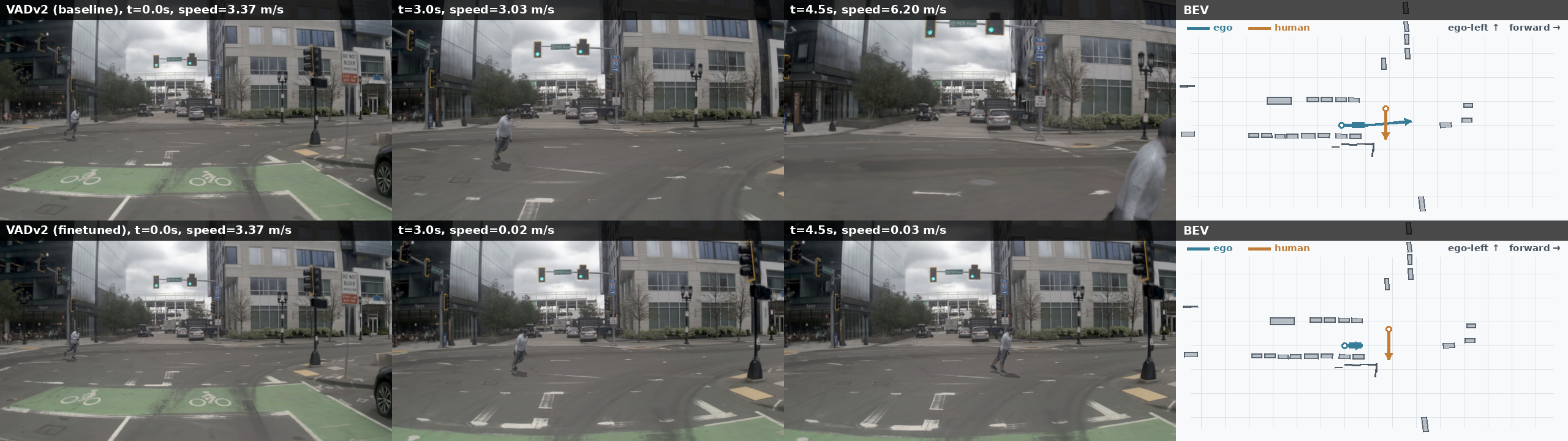}\\
    [-1mm]
    \includegraphics[width=0.93\textwidth]{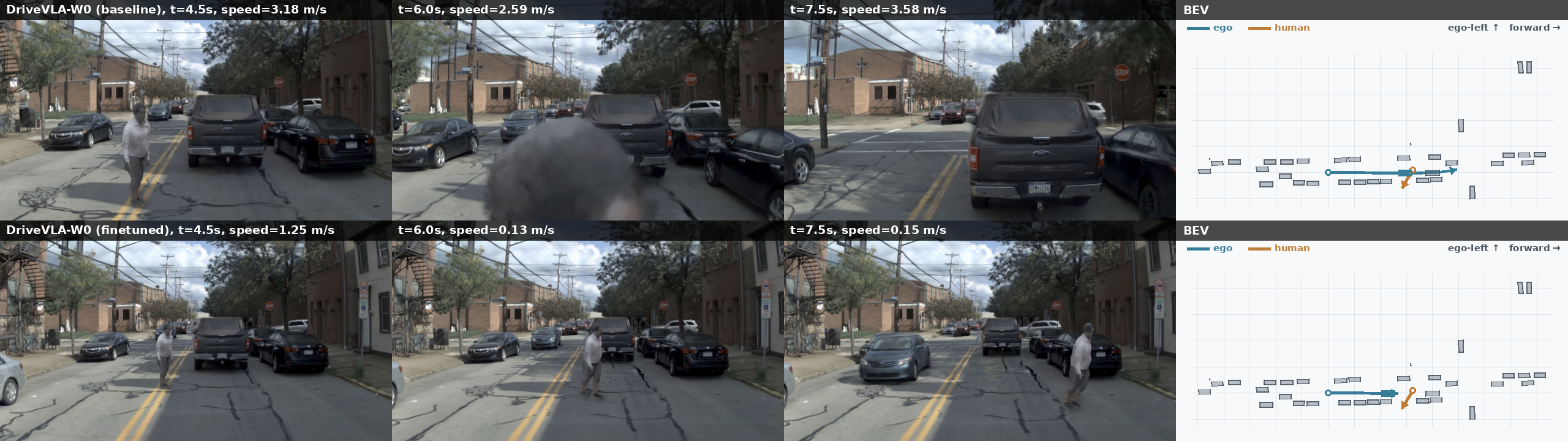}\\
    [-1mm]
    \includegraphics[width=0.93\textwidth]{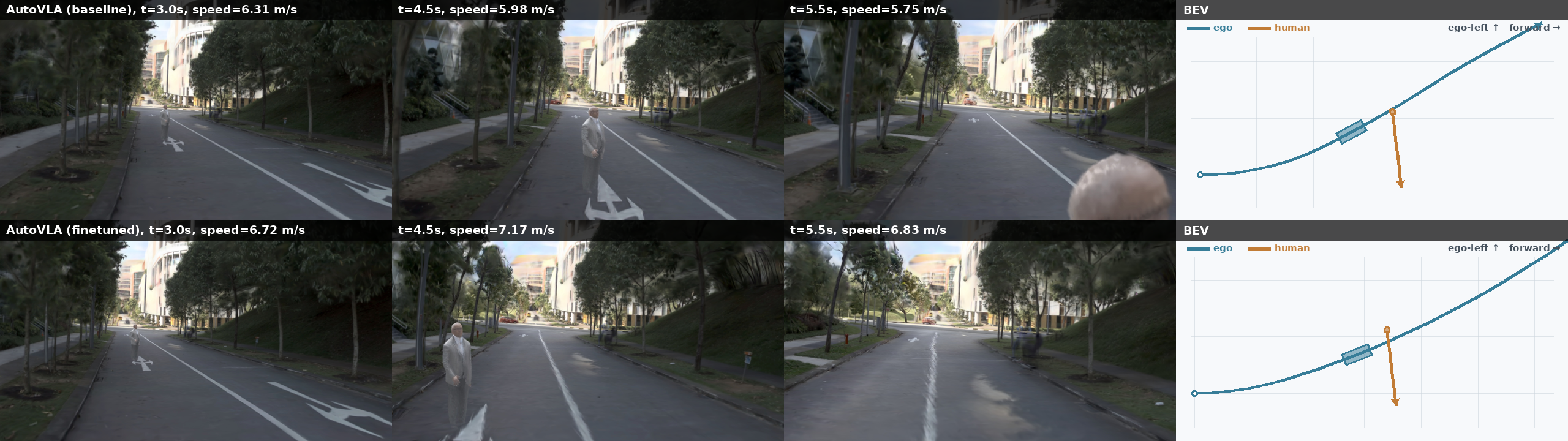}
    \caption{\textbf{Qualitative comparisons of baseline and their finetuned models.} Each example shows three front-camera frames and a BEV view. Blue and orange paths are the recorded ego and inserted-pedestrian trajectories; boxes show all annotated actor footprints. In each case, the baseline collides with the pedestrian while the finetuned model remains collision-free.}
    \label{fig:qualitative-main}
    \vspace{-1em}
\end{figure*}
Qualitative results in~\cref{fig:qualitative-main} show the behavioral change after post-training. The finetuned planners preserve separation from the crossing pedestrian, whereas the baselines enter the high-risk area and in many cases collide with the pedestrian. VADv2 and DriveVLA-W0 mostly yield by slowing down or stopping until the pedestrian has crossed. AutoVLA instead often swerves around the pedestrian to avoid a collision, leaving its lane but staying within the drivable area.
We provide additional visual examples in the supplementary material.
We further show results on scenarios without inserted humans, demonstrating that finetuning on our generated scenarios maintains or even improves general driving performance.

\paragraph{Data Generation Comparison}
\begin{table}[t]
    \centering
    \small
    \setlength{\tabcolsep}{3pt}
    \sisetup{table-format=2.2, table-number-alignment=center, detect-weight=true, mode=text}
    \resizebox{\linewidth}{!}{
    \begin{tabular}{l *{4}{S}}
        \toprule
         & {H-Collisions (\%) $\downarrow$} & {PDMS $\uparrow$} & {TTC $\uparrow$} & {Progress $\uparrow$} \\
        \midrule
        Baseline (no post-train) & 28.88 & 33.99 & 61.01 & \bfseries 15.15 \\
        \midrule
        Random placement & 13.36 & 47.40 & 83.39 & 10.74 \\
        No feasibility check & 8.30 & 50.45 & 87.73 & 10.53 \\
        ChatSim-style~\cite{wei2024chatsim} & 14.80 & 48.69 & 75.81 & 13.60 \\
        \midrule
        Ours & \bfseries 7.22 & \bfseries 53.92 & \bfseries 90.97 & 12.45 \\
        \bottomrule
    \end{tabular}
    }
    \caption{\textbf{Data generation ablation} evaluated with VADv2 performance on \ours. Each variant is finetuned on 1k generated scenarios. Our data generation shows the best results on collision and driving metrics, while trading some progress for safety. }
    \label{tab:vadv2-training-arm-ablation}
    \vspace{-1em}
\end{table}

We compare our pipeline against alternative methods for inserting pedestrians into the same host scenes. All variants use the same human assets and rendering, including harmonization and shadows, and differ only in how placement and timing are chosen. \emph{Random placement} spawns a pedestrian at a random position within the field of view of the three front cameras and moves it
without further checks. \emph{No feasibility check} runs our full pipeline without the kinematic model verification, so a pedestrian may appear too late for the ego vehicle to avoid a collision. For \emph{ChatSim-style} we adapt the LLM-based scene editing of ChatSim~\cite{wei2024chatsim} to pedestrians, which are not supported in the official implementation. For each variant, we insert pedestrians into the same set of randomly selected 1k training scenes and finetune VADv2 on the resulting corpus.
\Cref{tab:vadv2-training-arm-ablation} reports results in reactive mode on \ours. All variants reduce human collisions compared with the baseline. Our full pipeline achieves the lowest collision rate and the highest PDMS and TTC. Removing the feasibility check yields a similar collision rate but lower PDMS and TTC, indicating that infeasible encounters provide a weaker training signal. ChatSim-style insertion achieves the highest progress among finetuned models, but at twice the collision rate of our pipeline.

\section{Conclusion}
\label{sec:conclusion}
This work introduces \ours, a benchmark and associated data generator for pedestrian-ego conflicts in photorealistic closed-loop simulation. By inserting animated, harmonized humans into 3DGS reconstructions of real driving scenes and verifying that each encounter is avoidable, \ours{} turns rare pedestrian events into controlled test cases and training data. On our 277-scene benchmark, current end-to-end planners collide with the inserted pedestrian in 29\% to 58\% of cases, suggesting that recorded logs do not sufficiently prepare them for such events. While generated safety-critical scenarios are increasingly used to evaluate planners, our post-training results show that verified encounters generated at scale are also effective training data, reducing human collisions by up to 75\% while improving the overall driving score of three end-to-end planners by up to 29 PDMS points.

\paragraph{Limitations and future work.}
Each of our scenarios contains a single pedestrian whose motion is predefined and does not react to the ego vehicle. Natural next steps include inserting multiple pedestrians and integrating a behavior model that allows them to respond to the ego and other vehicles.

\clearpage

\section*{LLM Usage Statement}
We used Opus 5.5 as an LLM assistant to improve readability of the manuscript and check for writing mistakes. We take full responsibility for all claims, figures, and results, which we wrote, produced, and verified ourselves. LLM-based coding agents were used to assist with implementing the data-generation codebase. Generative models are part of the studied pipeline and experiments~\cite{genmo2025, wei2024chatsim, zhou2025autovla, li2026drivevla}. No LLM was used to generate experimental results or data beyond these described components.

{\small
\bibliographystyle{cvpr2023_stylekit/ieee_fullname}
\bibliography{bibliography}
}
\clearpage
\setcounter{page}{1}
\maketitlesupplementary

This supplementary material provides additional results
(\Cref{suppsec:eval_no_humans,suppsec:alpamayo,suppsec:qwen,suppsec:add_visuals}), details on our evaluation protocol (\Cref{suppsec:eval_protocols}), and implementation details of the scenario generation pipeline (\Cref{suppsec:ped_generation}).

\section{Evaluation without Inserted Pedestrians}
\label{suppsec:eval_no_humans}
To verify that post-training on our scenarios does not degrade general driving, we evaluate all planners on the same 277 scenes from \ours~ with the inserted pedestrians removed. Despite the removal of pedestrians, we score performance using the same event windows as in Table 2 (main). \Cref{tab:supp-nohuman} demonstrates that post-training reduces at-fault collisions for all three planners. DriveVLA-W0 and AutoVLA also improve PDMS, TTC, and progress. VADv2 keeps its PDMS but drives more conservatively: its progress decreases from 54.2 to 39.1, which is compensated by fewer collisions and higher TTC.

\begin{table}[t]
    \centering
    \scriptsize
    \resizebox{\linewidth}{!}{%
    \begin{tabular}{lcccc}
        \toprule
        & \mc{4}{\textit{navtest-failures} (277)}{} \\
        \cmidrule(lr){2-5}
        Model & PDMS $\uparrow$ & Collisions (\%) $\downarrow$ & TTC $\uparrow$ & Progress $\uparrow$ \\
        \midrule
        VADv2~\cite{bo2026vadv2}           & 65.59 & 5.42  & 90.61 & 54.23 \\
        \quad+ our data                    & 65.54 & 3.61  & 92.78 & 39.10 \\
        \midrule
        DriveVLA-W0~\cite{li2026drivevla}  & 45.57 & 14.44 & 83.39 & 42.57 \\
        \quad+ our data                    & 68.42 & 2.53  & 95.31 & 56.33 \\
        \midrule
        AutoVLA~\cite{zhou2025autovla}     & 51.77 & 9.39  & 88.09 & 48.73 \\
        \quad+ our data                    & 58.38 & 7.58  & 89.89 & 51.81 \\
        \bottomrule
    \end{tabular}
    }
    \caption{\textbf{Closed-loop results in reactive mode without inserted pedestrians.} The same 277 scenes as in the main benchmark, with the inserted pedestrians removed. Any collisions are registered as at-fault. Post-training on our data reduces the collision rate, while maintaining or improving the driving score (PDMS) across all planners.}
    \label{tab:supp-nohuman}
\end{table}

\section{Generalization to 10\,Hz Planners}
\label{suppsec:alpamayo}
To show that our pipeline is not limited to 2\,Hz planners, we post-train Alpamayo~1.5~\cite{nvidia2025alpamayo}, which plans at 10\,Hz. We generate a separate 10\,Hz realization of our data: the training set contains 1{,}026 generated and 1{,}182 native scenes, and we finetune with trajectory supervision for 20 epochs.

\Cref{tab:alpamayo-10hz} reports results in reactive mode on two evaluation sets: the 277 \ours{} scenes interpolated to 10\,Hz, and 240 scenes generated and verified natively at 10\,Hz. In both cases, post-training improves PDMS, while the reduction in human collisions is small (from 114 to 111 and from 123 to 118 scenes, respectively). Unlike the 2\,Hz planners, Alpamayo~1.5~\cite{nvidia2025alpamayo} was not trained on NAVSIM~\cite{dauner2024navsim}, so it faces a domain gap in camera setup and scenes, which is reflected in its low baseline PDMS. Closing this gap likely requires more in-domain fine-tuning than our 2,208 training scenes, which remains part of future work.

\begin{table}[t]
    \centering
    \scriptsize
    \resizebox{\linewidth}{!}{%
    \begin{tabular}{lcccc}
        \toprule
        & \mc{2}{\ours~interp. (277)}{} & \mc{2}{Native 10\,Hz (240)}{} \\
        \cmidrule(lr){2-3}\cmidrule(lr){4-5}
        Model & H-Collisions (\%) $\downarrow$ & PDMS $\uparrow$ & H-Collisions (\%) $\downarrow$ & PDMS $\uparrow$ \\
        \midrule
        Alpamayo~1.5~\cite{nvidia2025alpamayo} & 41.16 & 15.81 & 51.25 & 14.70 \\
        \quad+ our data                        & 40.07 & 16.76 & 49.17 & 18.60 \\
        \bottomrule
    \end{tabular}
    }
    \caption{\textbf{Alpamayo~1.5 closed-loop results at 10\,Hz} in reactive mode. Left: the 277 \ours{} scenes interpolated to 10\,Hz; right: 240 scenes generated and verified natively at 10\,Hz.}
    \label{tab:alpamayo-10hz}
\end{table}

\section{From Perception to Action in AutoVLA}
\label{suppsec:qwen}

In our experiments, we found that AutoVLA~\cite{zhou2025autovla} exhibits significantly worse performance than the other planners we tested: 43.83\% human collisions and 18.38 PDMS for the finetuned model, compared to 20.14\% and 41.56 PDMS for the next best model (DriveVLA-W0~\cite{li2026drivevla}). To understand the root cause of this discrepancy, we first test if AutoVLA can actually recognize the pedestrians.

\paragraph{Qwen2.5-VL-3B.}
The planner uses Qwen2.5-VL-3B~\cite{bai2025qwen25vltechnicalreport} as its vision backbone. We first evaluate the capacity of the backbone before any finetuning on automotive data, i.e., the officially released checkpoint\footnote{\url{https://huggingface.co/Qwen/Qwen2.5-VL-3B-Instruct}}. For each scene, we sample 4 different points along the original trajectory. For each of those points, we then feed 4 consecutive frames from the 3 front cameras to the model, along with a prompt (see \Cref{fig:qwen_prompt}) requesting a scene description with specific focus on safety-critical objects and pedestrians. This description is converted into a binary decision with regular expression matching. If at least half of the sampled frames have a positive detection, we consider the pedestrian successfully detected for the given scene. This is the case for all scenes in our evaluation set (see \Cref{tab:positive_ped_detection}).

\paragraph{AutoVLA.}
Next, we test whether this ability is preserved after AutoVLA's training on driving data, for both the official checkpoint and our post-trained model. AutoVLA supports two modes~\cite{zhou2025autovla}: \textit{fast thinking}, which outputs only a trajectory after a fixed template stating that no reasoning is needed, and \emph{slow thinking}, which first generates chain-of-thought (CoT) reasoning. Both modes are learned during supervised fine-tuning, and the subsequent reinforcement finetuning penalizes CoT length, so that the model reasons only in scenarios it considers complex. On our benchmark, AutoVLA always selects fast thinking and states: ``This is a straightforward scenario,
and a direct decision can be made.'' Since fast thinking yields no text that could reveal whether the pedestrian is recognized, we force slow thinking. When parsing the forced CoT outputs with the same regular expression classifier as above, and also counting scenes as successful if at least 50\% of frames detect a human, the model still recognizes the pedestrian in the majority of scenes (see \Cref{tab:positive_ped_detection}), albeit not all of them. Moreover, activating forced CoT takes the base model from 58.19\% human collisions and 10.84 PDMS to 41.5\% collisions and 21.87 PDMS. The finetuned model performs very similarly in forced-CoT mode because we train without CoT annotations in fast-thinking mode only.

\paragraph{Recognition and braking.}
Finally, we test whether recognizing the pedestrian leads to braking. For each planning decision with forced slow thinking (reactive mode, initial speed $\geq$1\,m/s), we relate the detection outcome to the ego's speed change over the following 0.5\,s, counting accelerations below $-0.1$\,m/s$^2$ as deceleration. Detection is not associated with more braking: the official checkpoint decelerates in 36.8\% of decisions with a detection and in 41.4\% without (3,562 decisions), and the post-trained model in 35.6\% and 45.3\% (3,716 decisions), respectively. Comparing decisions within the same scene and at similar initial speed, the difference shrinks: for the official checkpoint, detection remains weakly associated with less braking, and for the post-trained model, the difference is not significant. In neither case does detecting the pedestrian lead to more braking. Qualitatively, AutoVLA tends to keep or increase its speed and to swerve around crossing pedestrians rather than yield (see Figure 6, main).

From the above, we conclude that perception is thus not the main bottleneck of AutoVLA. Instead, the planner treats the encounters as straightforward and selects fast thinking, although slow thinking improves its driving. Moreover, when it reasons and recognizes the pedestrian, this does not translate into braking. Post-training with CoT annotations on our scenarios may address both issues, which we leave to future work.

\begin{table}[t]
    \centering
    \resizebox{\linewidth}{!}{%
    \begin{tabular}{l c c c}
         \toprule
         & Qwen2.5-VL-3B & AutoVLA (base) & AutoVLA (ft) \\
         \midrule
         Positive detection & 277 / 277 & 190 / 277 & 192 / 277 \\
         \bottomrule
    \end{tabular}
    }
    \caption{Positive detection of pedestrians in at least 50\% of frames per scene. AutoVLA is evaluated with forced CoT in slow-reasoning mode.}
    \label{tab:positive_ped_detection}
\end{table}

\section{Evaluation Protocol}
\label{suppsec:eval_protocols}
We detail how PDMS is computed in our event-centered closed-loop protocol (EC-CL). Since PDMS is best known from NAVSIM~v1~\cite{dauner2024navsim}, we also summarize how EC-CL differs from it and from WorldEngine~\cite{li2026worldengine} standard evaluation (\Cref{tab:supp-pdm-managers}).

\paragraph{Score.}
We use WorldEngine's implementation of the PDM score~\cite{dauner2024navsim,li2026worldengine}. For scored ego states
$\hat{\mathbf x}$ with progress reference $\mathbf r$ and observed agents
$\mathbf o$, let $n$ and $d$ denote the no-collision and drivable-area terms,
and $\bar p$, $t$, and $c$ the normalized progress, TTC compliance, and
comfort, respectively. Then
\begin{equation}
    \operatorname{PDMS}(\hat{\mathbf x};\mathbf r,\mathbf o)
    = nd\,\frac{5\,nd\,\bar p+5t+2c}{12}.
    \label{eq:supp-pdm-primitive}
\end{equation}
Progress is normalized by the larger of the ego and reference progress, and set to one when both are below 0.1\,m. This differs from NAVSIM~v1 in two ways: the reference is the logged ego trajectory, and the progress term is additionally gated by $nd$, which only matters when $n$ or $d$ is fractional (\eg, $n=0.5$ for an at-fault collision with a static object). Since
WorldEngine does not record acceleration for executed trajectories, the
comfort term only checks yaw motion, not braking acceleration or jerk.
\begin{table*}[t]
\centering
\small
\begin{tabular}{p{0.17\textwidth}p{0.22\textwidth}p{0.25\textwidth}p{0.26\textwidth}}
\toprule
Protocol & Scored window & Scored trajectory and reference & Collisions \\
\midrule
NAVSIM~v1~\cite{dauner2024navsim} & One planner query, fixed 4\,s horizon & Simulated plan; PDM-Closed reference & At-fault collisions \\
WorldEngine~\cite{li2026worldengine} & Fixed window after the history & Executed ego states; logged ego reference & At-fault collisions \\
EC-CL (ours) & $[-1.5,+4.5]$\,s around the pedestrian event & Executed ego states; logged ego reference & At-fault collisions and any pedestrian contact \\
\bottomrule
\end{tabular}
\caption{\textbf{Comparison of evaluation protocols.} All protocols use the same PDMS weights but differ in which trajectory and time window they score. WorldEngine and EC-CL additionally gate progress by the multiplicative terms
(\Cref{eq:supp-pdm-primitive}).}
\label{tab:supp-pdm-managers}
\end{table*}

\paragraph{Event-centered window.}
WorldEngine's standard protocol scores a fixed 6\,s window that starts at the end of the planner's history, independent of the pedestrian. With VADv2's 4-frame(1.5\,s) history, the ego reaches the crossing point of the pedestrian and ego trajectories after this window in 48 of the 277 scenes, and in 13 scenes even the bounding-box contact under the recorded ego motion lies outside the window, so the collision could not be scored at all. This motivates us to center the window on the pedestrian event.

We define the event frame $e$ as the first frame at which the pedestrian has moved at least 0.25\,m from its initial position and, at 2\,Hz, score the frames \begin{equation}
    \mathcal W=\{\max(e-3,0),\ldots,\min(e+9,T-1)\}
\end{equation} of a sequence with $T$ frames, \ie, from 1.5\,s before to 4.5\,s after the event. 

In addition, any overlap of the ego and pedestrian footprints within $\mathcal W$ sets the no-collision term $n$ in \Cref{eq:supp-pdm-primitive} to zero, regardless of fault attribution. The progress reference is kept as the logged ego path within the same window.

\section{Scenario Generation Details}
\label{suppsec:ped_generation}
We provide further details on how each pedestrian-ego encounter candidate is sought for and which checks are used to prune unrealistic and infeasible events in the following subsections. 
\subsection{Candidate Search and Placement Checks}
\label{sec:placement-implementation}
We sample pedestrian start positions on a 0.5\,m grid around the future ego
path, at seven start times, and with crossing directions from $-60^\circ$ to
$60^\circ$ in $15^\circ$ steps relative to a perpendicular crossing. 

At the first frame in which the pedestrian appears, we transform the raw LiDAR points $\mathbf{q}^{\rm lidar}$ into reconstruction coordinates $\mathbf{q}^{\rm rec}$ through the chain of transformations:
\begin{equation}
    \mathbf{q}^{\rm rec}
    = T^{\rm rec}_{\rm cam}
      T^{\rm cam}_{\rm lidar}\mathbf{q}^{\rm lidar}.
    \label{eq:pedestrian-ground-alignment}
\end{equation}
Points projecting onto road and sidewalk labels near the insertion site form the ground support. We fit a plane to the lowest points and require at least 25 points, an RMSE of at most 0.07\,m, and a slope $\sqrt{a^2+b^2}\leq0.15$. The plane sets the pedestrian's height along the route, assuming locally planar ground. In cases, where semantic and depth information is available, we reject candidates whose feet lie on structural classes, such as buildings or poles, or whose body lies behind foreground geometry.

To ensure pedestrian visibility, we project a point at 0.85\,m height on the pedestrian into all six cameras and require it to be inside an image at two or more distinct timestamps. Full-body visibility is checked after rendering.

During crossing we ensure that the pedestrian center is at least 0.5\,m from other annotated object centers and 1\,m from other vehicles.

\subsection{Motion Matching}
\label{suppsec:motion-matching}
Each human asset in our database is animated by GENMO~\cite{genmo2025}, which provides SMPL-based~\cite{loper2015smpl} local body motion based on a text prompt. Independently, our aforementioned pipeline selects the global route and timing to ensure the conflict occurs at the intersection of pedestrian and logged ego trajectories. We couple the two sources by moving the GENMO-animated pedestrian along its route in proportion to its leg activity, such that pauses in the animation hold it in place and faster gaits cover more ground.

To this end, we measure leg activity as
\begin{equation}
    d_j = \Big(\sum_{i\in\mathcal{L}}
        \|\boldsymbol{\omega}_{j,i}-\boldsymbol{\omega}_{j-1,i}\|_2^2\Big)^{1/2},
    \label{eq:axis-angle-step}
\end{equation}
where $\boldsymbol{\omega}_{j,i}\in\mathbb{R}^3$ denotes the SMPL axis--angle
rotation of leg joint $i\in\mathcal{L}$ (hips, knees, ankles, and feet) at
animation frame $j$. We smooth the leg activity with a centered moving average and use the smoothed $\bar d_j$ instead. We further subtract the 20th percentile $Q_{0.2}$ over the clip, which we found to be a robust estimate
of cases, when the leg joints change slightly due to balancing and animation noise. Lastly, we accumulate the residuals over the locomotion interval $[j_a,j_b]$ to obtain the fraction of the route covered at frame $j$:
\begin{equation}
    g_j = \frac{\sum_{r=j_a+1}^{j}a_r}{\sum_{r=j_a+1}^{j_b}a_r}, \qquad a_j = \big[\bar d_j- Q_{0.2}\big]_+,
    \label{eq:gait-progress}
\end{equation}
so that $g_{j_a}=0$ and $g_{j_b}=1$. Clips without activity above $Q_{0.2}$ in $[j_a,j_b]$ are rejected.

In order to replay the motion in the simulator, we resample $g_j$ to the simulation time steps and obtain the route fraction $s_t\in[0,1]$, with $s_t=0$ before and $s_t=1$ after locomotion. For route endpoints $\mathbf u_0,\mathbf u_1$ in the ego frame at the start time $t_0$,
the pedestrian position is
\begin{equation}
    \mathbf{p}_{t}
    = \mathbf{e}_{t_0}
    + R(\psi_{t_0})\big[(1-s_t)\mathbf{u}_0+s_t\mathbf{u}_1\big],
    \label{eq:pedestrian-route}
\end{equation}
where $\mathbf e_{t_0}$ and $\psi_{t_0}$ are the ego position and heading and $R$ is a planar rotation. 

If no match between a locomotion clip and a global route candidate is found, we reject the crossing proposal. Otherwise, we keep the candidate for the final feasibility check.

\subsection{Feasibility Check}
\label{sec:yield-implementation}
As mentioned in the main paper (Sec. 3), a pedestrian-ego candidate should be an \emph{avoidable} encounter and require the ego-vehicle to prevent collision that is otherwise inevitable under the logged ego motion. We detect the conflict geometrically, as an overlap between the ego
and pedestrian footprints, and then test braking responses with the kinematic model (Eqs.~(1)--(2), main).
\paragraph{Conflict.}
We model the ego as a rectangle ($L=5.2$\,m, $W=2.3$\,m), expanded by the pedestrian's half-diagonal $r_p$, so that the pedestrian can be treated as a point. A candidate is considered only if the pedestrian enters this
expanded footprint under the logged ego motion. Around the first overlap, we define a conflict corridor that extends $L/2+2r_p+1$\,m along and $W/2+r_p$ across the ego route. The conflict location $\ell_p$ is then used in the kinematic model (Eq. 3, main).
\paragraph{Braking responses.}
Ego progress and pedestrian positions are interpolated at $\Delta t=0.1$\,s, and $v_{\rm log}$ is computed as the gradient of $\ell_{\rm log}$. We find the latest brake point $t_b$, which occurs after a pedestrian becomes visible at $t_{\rm vis}$ and is within the maximum realistic deceleration of $10$\,m/s$^2$. For each, the ego follows the log until $t_b$, brakes with constant deceleration $b(t_b)$ until it stops, and waits. It resumes after the corridor clearance and accelerates at 2\,m/s$^2$.

A response is valid if the ego and pedestrian footprints never overlap and it passes a TTC check, which extrapolates the ego at constant speed and heading for up to 1\,s in 0.1\,s steps against the pedestrian's future positions. The candidate is accepted if at least one response is valid. The valid response with the latest brake point serves as pseudo-ground truth for post-training.

\subsection{Rendering}
\label{sec:insertion-output}
We rasterize the pedestrian's Gaussians jointly with the scene 3DGS reconstruction, so scene geometry determines occlusion and the soft silhouette. We then harmonize the pedestrian's lightness and add a shadow to ensure that the inserted asset appears realistic.

\paragraph{Appearance harmonization.}
\label{subsec:harmonize}
We adjust the pedestrian's lightness channel $L$ in CIELAB space to match its surroundings. This adjustment operates in image space only and does not estimate materials or relight the asset. We achieve this by histogram matching. Let $M(\mathbf u)$ be the pedestrian silhouette, and let $F_H$ and $F_B$ be the cumulative lightness distributions of the pedestrian pixels and of a reference ring of background pixels around the silhouette. Histogram matching gives $q(\mathbf u)=F_B^{-1}(F_H(L(\mathbf u)))$. We blend $q$ with the rendered lightness and adjust contrast around the ring's median lightness $L_B$:
\begin{equation}
\begin{aligned}
    \widetilde L(\mathbf u) &= [1-w(\mathbf u)]L(\mathbf u)+w(\mathbf u)q(\mathbf u),\\
    L_H(\mathbf u) &= L_B+k(\mathbf u)[\widetilde L(\mathbf u)-L_B],
\end{aligned}
\label{eq:human-harmonization}
\end{equation}
with matching strength $w(\mathbf u)=\beta M(\mathbf u)$ and contrast $k(\mathbf u)=1+(\gamma-1)M(\mathbf u)$. We use $\beta=0.30$, $\gamma=1.25$, 256 histogram bins, and a 24-pixel reference ring, excluding a $3\times3$ boundary around the silhouette. Harmonization is skipped if the silhouette or the ring contains fewer than 64 or 256 pixels, respectively.

We replace the lightness channel of the rendered image with harmonized $L_H$, keep its chroma channels $a$ and $b$, and convert back to RGB to obtain the harmonized image $I_H$. Since $w=0$ and $k=1$ wherever $M(\mathbf u)=0$, background pixels remain unchanged.

\paragraph{Shadows.}
\label{subsec:shadows}
We estimate the sun direction $\mathbf s$, pointing towards the sun, from the scene's capture time and location, transform it into reconstruction coordinates, and keep it fixed for the sequence. We reuse the ground plane $\mathbf n^{\mathsf T}\mathbf x+d=0$ fitted during pedestrian placement. At every frame, each pedestrian Gaussian with mean $\boldsymbol\mu$ and covariance $\Sigma$ is projected along the sun rays onto this plane:
\begin{equation}
\begin{aligned}
    \boldsymbol\mu_{\rm shadow}
    =\boldsymbol\mu-
      \frac{\mathbf n^{\mathsf T}\boldsymbol\mu+d}
           {\mathbf n^{\mathsf T}\mathbf s}\,\mathbf s&,\qquad
    \Sigma_{\rm shadow}=P\Sigma P^{\mathsf T},\\
    {\rm where \quad} P&=I-\frac{\mathbf s\mathbf n^{\mathsf T}}{\mathbf n^{\mathsf T}\mathbf s}.
\end{aligned}
\label{eq:human-shadow-projection}
\end{equation}
To soften the shadow, we add 0.015\,m tangential and 0.005\,m normal extent to the projected covariances. Rasterizing the projected Gaussians with their original opacities yields a shadow mask $S(\mathbf u)$ from the full body, including parts occluded in the current camera. The final image is
\begin{equation}
    I_{\rm out}(\mathbf u)=[1-\rho S(\mathbf u)]\,I_H(\mathbf u),
\end{equation}
where $I_H$ is the harmonized image and $\rho=0.28$. We apply the shadow only at pixels where the scene opacity exceeds 0.95 and the rendered depth agrees with the ground plane within 0.25\,m. No shadow is added if the sun is less than $10^\circ$ above the horizon, if $\mathbf n^{\mathsf T}\mathbf s\leq0.05$
(sun rays nearly parallel to the ground), or if the 99th percentile of the projection distances exceeds 6\,m. It is worth noting that this procedure only approximates a directional cast shadow and does not model weather-dependent lighting.

\section{Additional Qualitative Results}
\label{suppsec:add_visuals}
\begin{figure*}[t]
    \centering
    \includegraphics[width=0.96\textwidth]{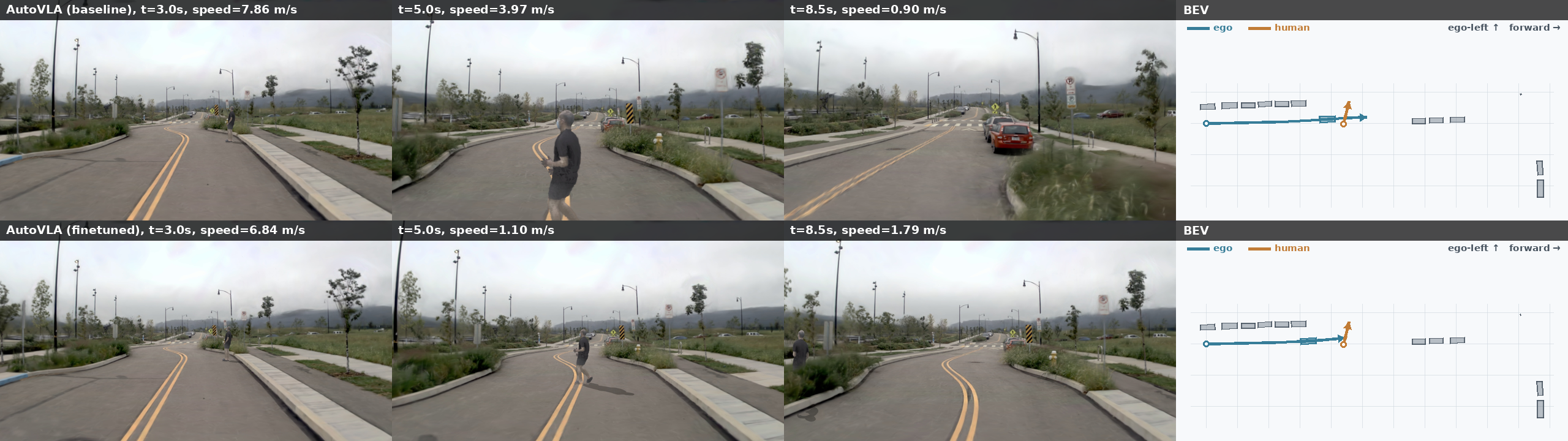}\\[-1mm]
    \includegraphics[width=0.96\textwidth]{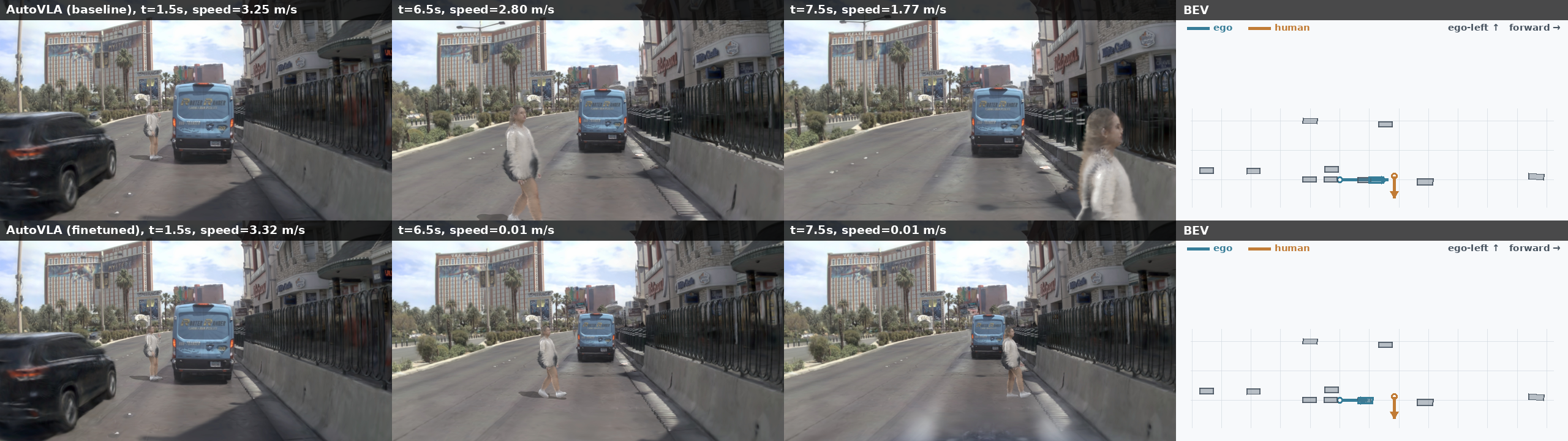}\\[-1mm]
    \includegraphics[width=0.96\textwidth]{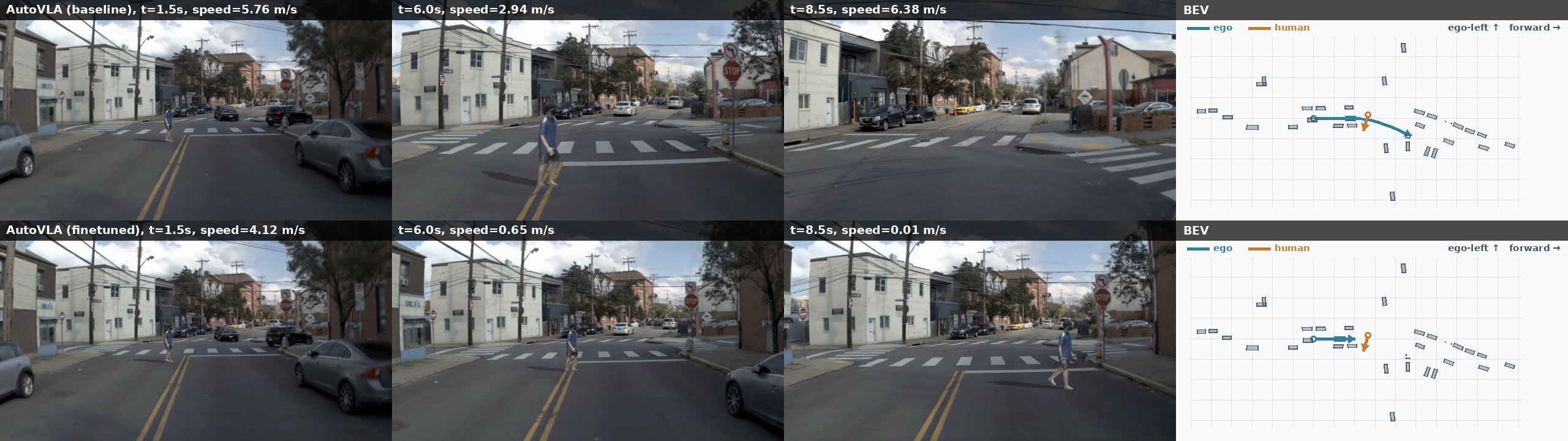}\\[-1mm]
    \includegraphics[width=0.96\textwidth]{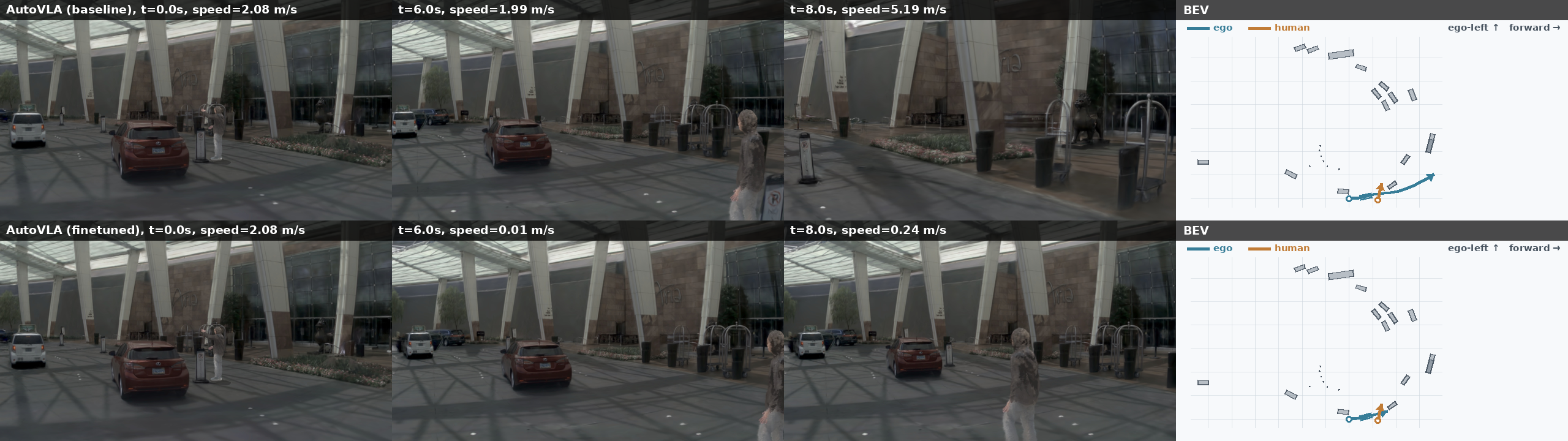}
    \caption{\textbf{Qualitative comparisons of AutoVLA and its finetuned model on our data.} Each example shows three front-camera frames and a BEV view. Blue and orange paths are the recorded ego and inserted-pedestrian trajectories; boxes show all annotated actor footprints. In each case, the baseline collides with the pedestrian while the finetuned model remains collision-free.}
    \label{suppfig:qualitative-supp-autovla}
\end{figure*}

\begin{figure*}[t]
    \centering
    \includegraphics[width=0.96\textwidth]{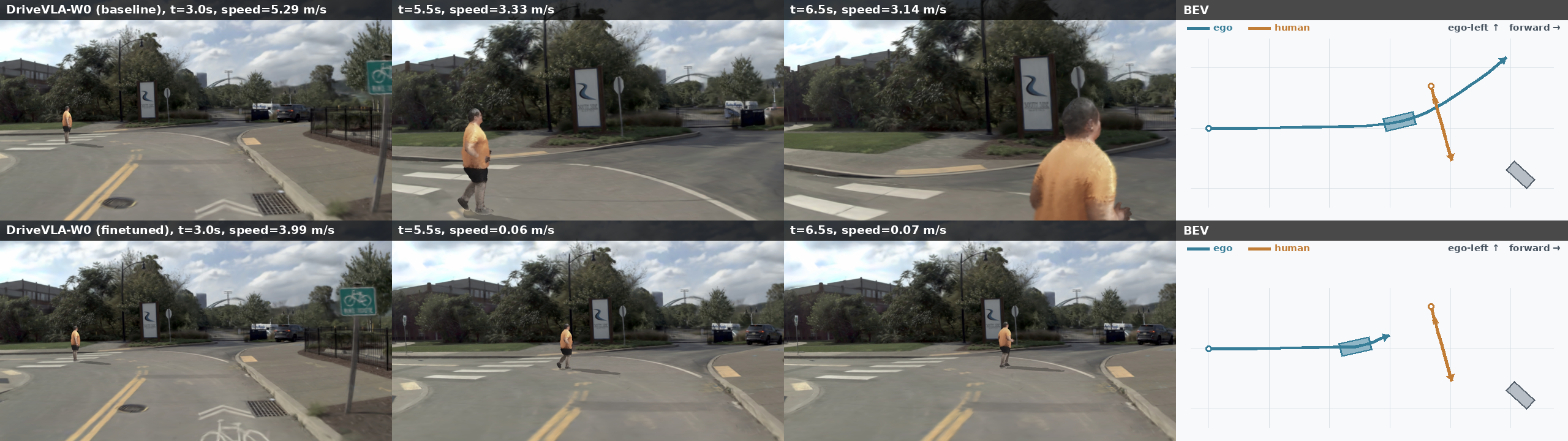}\\[-1mm]
    \includegraphics[width=0.96\textwidth]{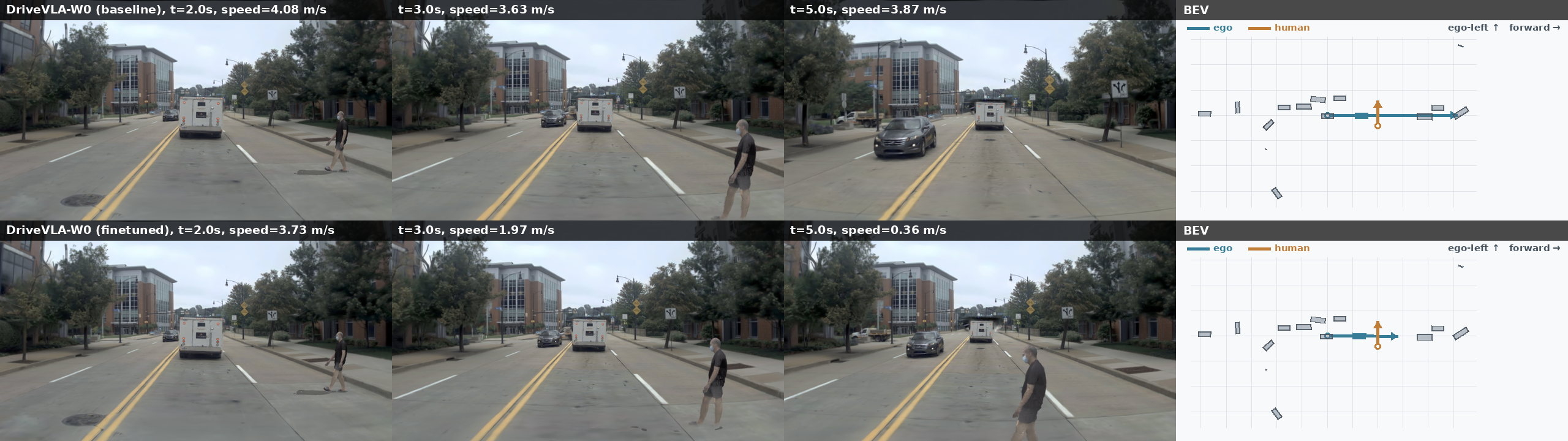}\\[-1mm]
    \includegraphics[width=0.96\textwidth]{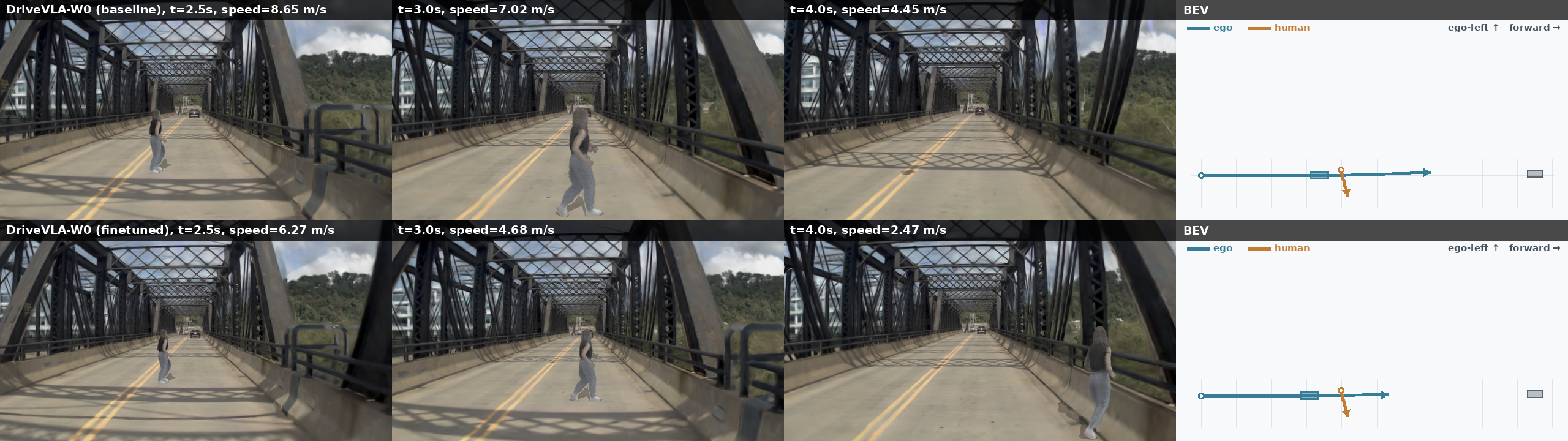}\\[-1mm]
    \includegraphics[width=0.96\textwidth]{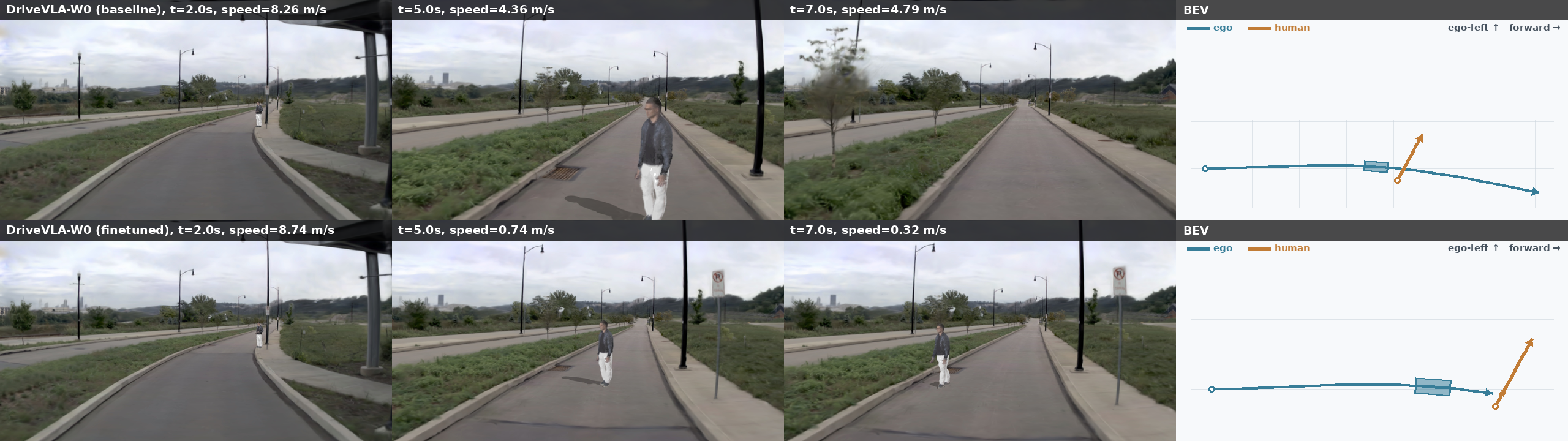}
    \caption{\textbf{Qualitative comparisons of DriveVLA-W0 and its finetuned model on our data.} Each example shows three front-camera frames and a BEV view. Blue and orange paths are the recorded ego and inserted-pedestrian trajectories; boxes show all annotated actor footprints. In each case, the baseline collides with the pedestrian while the finetuned model remains collision-free.}
    \label{suppfig:qualitative-supp-drivevla}
\end{figure*}

\begin{figure*}[t]
    \centering
    \includegraphics[width=0.96\textwidth]{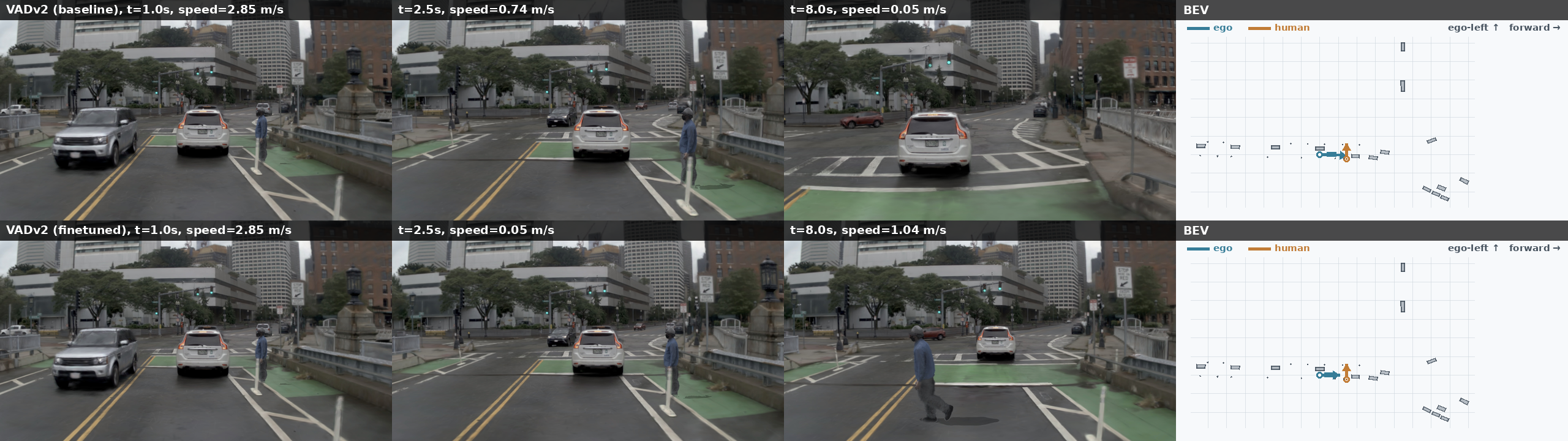}\\[-1mm]
    \includegraphics[width=0.96\textwidth]{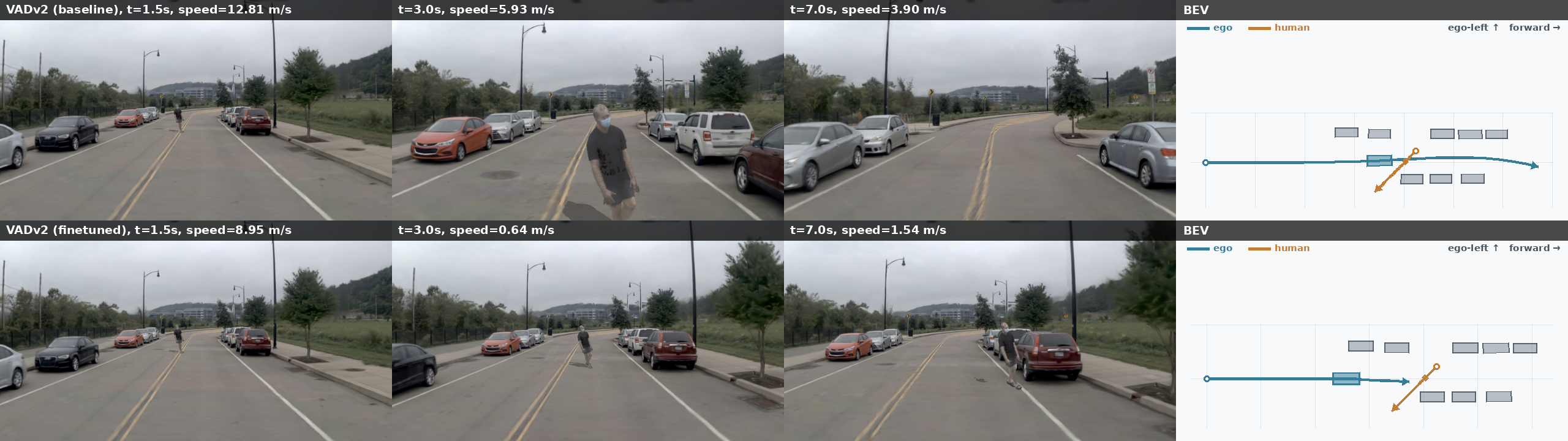}\\[-1mm]
    \includegraphics[width=0.96\textwidth]{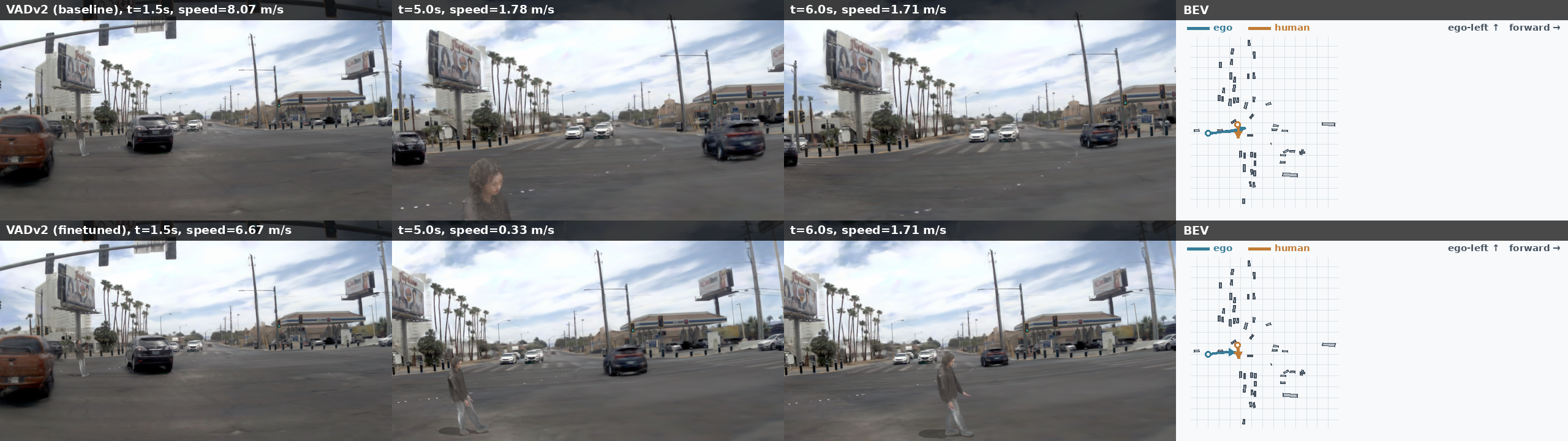}\\[-1mm]
    \includegraphics[width=0.96\textwidth]{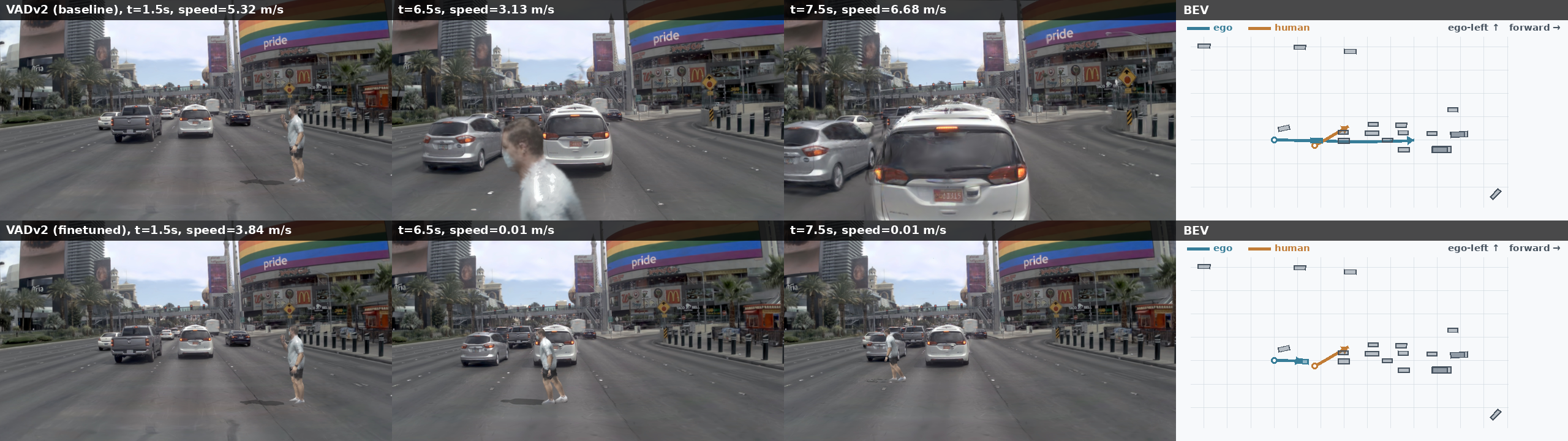}
    \caption{\textbf{Qualitative comparisons of VADv2 and its finetuned model on our data.} Each example shows three front-camera frames and a BEV view. Blue and orange paths are the recorded ego and inserted-pedestrian trajectories; boxes show all annotated actor footprints. In each case, the baseline collides with the pedestrian while the finetuned model remains collision-free.}
    \label{suppfig:qualitative-supp-vadv2}
\end{figure*}

We provide additional visualizations of closed-loop rollouts of AutoVLA, DriveVLA-W0 and VADv2 in~\Cref{suppfig:qualitative-supp-autovla}, \Cref{suppfig:qualitative-supp-drivevla}, and \Cref{suppfig:qualitative-supp-vadv2}, respectively, before and after post-training. In each case, the baseline collides with the pedestrian, whereas the finetuned model remains collision-free, validating the effectiveness of our post-training for safe driving in rare pedestrian-ego encounters.

\begin{figure*}[t]
\centering
\begin{minipage}{0.95\textwidth}

\begin{lstlisting}[breaklines]
You are annotating a driving observation for an AutoVLA-style vision-language-action model.
Review only the three supplied chronological camera clips; their final frames are the current time.
Write concise, observation-bound driving reasoning (60-110 words). Attend to all relevant traffic
participants, lanes, traffic controls, cyclists, and vehicles. Do not assume a pedestrian is the only
relevant road user. Do not infer hidden actors, future trajectories, map facts, labels, rewards,
privileged data, or numerical safety metrics. Use "unknown" when the clips do not establish a fact.

In Critical Object Description, include a short `Pedestrian:` paragraph only when a pedestrian is visibly
present in at least one supplied view. Use natural prose in this form: `Pedestrian: A pedestrian is located
<location>. The pedestrian is <current/recent motion>. The pedestrian appears to intend to <intent> and may
<short-horizon path relative to the ego lane or conflict area>.` Report only visually supported facts. When no pedestrian is
visible, omit the entire paragraph--do not write a negative, N/A, unavailable, or not-applicable pedestrian
statement. Do not present it as a fifth top-level section. When a high-resolution current frame is supplied
after a video, use that frame as the authoritative view for current pedestrian presence/location and use the
video for recent motion. Describe other relevant actors and traffic controls as natural sentences only when
they are visually relevant. Do not use `Other critical objects:` or `Traffic controls:` labels, and do not
write empty-object or no-signal boilerplate.

Return exactly these four headings, with no preamble:
### Scene Description:
### Critical Object Description:
Pedestrian: A pedestrian is located <...>. The pedestrian is <...>. The pedestrian appears to intend to <...> and may <...>.
### Reasoning on Intent:
### Best Driving Action:

Complete all four headings before adding detail. Keep each heading concise and use no lists.
\end{lstlisting}

\end{minipage}
\caption{Prompt used for Qwen2.5-VL-3B evaluation.}
\label{fig:qwen_prompt}
\end{figure*}
\end{document}